\documentclass[lettersize,journal]{IEEEtran}
\usepackage{amsmath,amsfonts}
\usepackage{algorithmic}
\usepackage{array}
\usepackage[caption=false,font=normalsize,labelfont=sf,textfont=sf]{subfig}
\usepackage{textcomp}
\usepackage{stfloats}
\usepackage{url}
\usepackage[dvipsnames]{xcolor} 
\usepackage[normalem]{ulem} 
\usepackage{booktabs} 
\usepackage{verbatim}
\usepackage{graphicx}
\def\BibTeX{{\rm B\kern-.05em{\sc i\kern-.025em b}\kern-.08em
		T\kern-.1667em\lower.7ex\hbox{E}\kern-.125emX}}
\usepackage{balance}
\usepackage{color} 
\usepackage{soul}  
\usepackage{scalerel}
\usepackage{tikz}
\usetikzlibrary{svg.path}

\definecolor{orcidlogocol}{HTML}{A6CE39}
\tikzset{
	orcidlogo/.pic={
		\fill[orcidlogocol] svg{M256,128c0,70.7-57.3,128-128,128C57.3,256,0,198.7,0,128C0,57.3,57.3,0,128,0C198.7,0,256,57.3,256,128z};
		\fill[white] svg{M86.3,186.2H70.9V79.1h15.4v48.4V186.2z}
		svg{M108.9,79.1h41.6c39.6,0,57,28.3,57,53.6c0,27.5-21.5,53.6-56.8,53.6h-41.8V79.1z M124.3,172.4h24.5c34.9,0,42.9-26.5,42.9-39.7c0-21.5-13.7-39.7-43.7-39.7h-23.7V172.4z}
		svg{M88.7,56.8c0,5.5-4.5,10.1-10.1,10.1c-5.6,0-10.1-4.6-10.1-10.1c0-5.6,4.5-10.1,10.1-10.1C84.2,46.7,88.7,51.3,88.7,56.8z};
	}
}

\newcommand\orcidicon[1]{\href{https://orcid.org/#1}{\mbox{\scalerel*{
				\begin{tikzpicture}[yscale=-1,transform shape]
					\pic{orcidlogo};
				\end{tikzpicture}
			}{|}}}}

\usepackage{hyperref} 

\usepackage[font=small,skip=2pt]{caption}

\begin{document}
	\title{An Infrastructure Independent Autonomous Software Stack for Resilient Navigation in Connectivity-Denied Environments: \\ AutoNav in B-L-U-E }
	
	\author{Mohamed Sabry\orcidicon{0000-0002-9721-6291} \textit{Graduate Student Member, IEEE} and Cristina Olaverri-Monreal\orcidicon{0000-0002-5211-3598} \textit{Senior Member, IEEE}
		\thanks{Johannes Kepler University Linz, Department Intelligent
			Transport Systems, Altenberger Straße 69, 4040 Linz, Austria. \texttt{\{mohamed.sabry, cristina.olaverri-monreal\}@jku.at}}}

	\setlength{\textfloatsep}{0.1\baselineskip }
	\setlength{\intextsep}{0.2\baselineskip }
	\setlength{\dbltextfloatsep}{7pt plus 2pt minus 4pt}  
	\setlength{\floatsep}{0.1\baselineskip }

	\maketitle
	
	\begin{abstract}
		The development of autonomous system modules has experienced rapid growth in recent years, however, they increasingly rely on specific inputs or dependencies, which introduce inherent limitations. For instance, some systems require GPS, others depend on predefined 3D maps, and many assume a stable internet connection. Each of these dependencies presents distinct challenges: 3D maps necessitate frequent remapping to account for environmental changes, GPS-based systems are vulnerable to signal disruptions leading to degraded performance, and internet stability is highly susceptible to real-world interference.
		In scenarios where maps, GPS-derived starting points and internet connection are absent, these approaches fail to function effectively.
		
		To address this gap, this paper introduces an infrastructure-independent automated waypoint navigation software stack prototype designed to traverse a given 2D trajectory defined by local xy-coordinates. The stack is engineered for challenging operational conditions, with the explicit goal of ensuring functional operation under various constraints related to external data sources. 
		
		The proposed system has been validated in a simulation environment of a closed test track. Results demonstrate real-time operation with an average execution latency sub 20 millisecond on a commercially available laptop. Preliminary tests indicated that while certain modules are essential for system operation, others primarily provide redundancy or enhance performance. Disabling or experiencing failures in these non-critical modules did not prevent the system from operating within its operational design domain, indicating a degree of fault tolerance and suggesting the presence of functional redundancy.
	\end{abstract}
	
	
	\vspace*{-4mm}
	\section{Introduction}
	
	Autonomous systems have advanced rapidly in recent years, driven by technologies such as Deep Learning (DL), enhanced communication capabilities, high-definition (HD) maps, and increasingly sophisticated modules that rely on a larger number of inputs. While these developments have significantly improved system performance, they have also increased the number of components and dependencies within autonomous systems. As a result, the likelihood of performance degradation due to missing, inaccurate, or unavailable input, such as communication data or map information, becomes higher, raising important concerns regarding the overall reliability and robustness of these systems. 
	In particular, DL-based methods have significantly advanced the field by enabling autonomous systems to learn complex representations directly from data and generalize across a wide range of operating scenarios.
	Nevertheless, the reliance on such approaches raises several limitations that must be carefully considered. For example, system behaviour in unforeseen situations raises concerns about reliability and safety in critical applications.
	
	A notable extension of DL-based methods is End-to-End autonomous driving, where a single model learns to generate vehicle control actions directly from inputs provided by perception, localization, and other onboard systems.
	
	For example, the ChauffeurNet autonomous navigation framework \cite{bansal2018chauffeurnet} relies on detailed infrastructure representations and comprehensive map information. However, such assumptions may not hold in all operating environments. In scenarios where neither map data nor GPS information is available, alternative navigation strategies are required.
	
	More generally, many autonomous driving systems complement DL-based approaches with multi-modal sensor suites, including cameras, LiDAR, radar, and other sensing modalities, to achieve robust environmental perception. In addition, HD maps are often used to provide information about static infrastructure elements such as traffic lights, road signs, and lane markings \cite{kato2018autoware}. While these resources can significantly enhance localization and navigation performance, they also introduce dependencies on pre-existing infrastructure knowledge. Consequently, changes in the physical environment, such as road maintenance, temporary traffic management measures, or construction work, may render previously acquired map information outdated, potentially affecting system reliability and operational robustness.
	
	In addition, many autonomous driving systems are tailored to specific operational design domains (ODDs) and optimized for particular driving contexts. Extending their operation to substantially different environments often requires considerable adaptation and validation efforts. This highlights the importance of lightweight fallback mechanisms that can provide a minimum level of autonomous functionality when the primary system encounters conditions outside its intended ODD.
	
	In response to these limitations, this paper proposes AutoNav in BLUE, a novel lightweight infrastructure-independent autonomy framework based on XY waypoint navigation in Beyond-Limited Unconnected Environments (BLUE). Unlike approaches that rely on extensive infrastructure knowledge or complex environmental representations, the proposed system is intended to provide a baseline level of autonomous functionality within a specific ODD.
	
	The paper focuses on the perception, path planning, decision making, and control modules in detail and provides a brief overview of the localization module. The mapping component is intentionally omitted as it is cost intensive, time consuming and prone to changes in the environment. These limitations make map-based approaches less suitable for reliable fallback solutions.
	
	The framework employs a lightweight Camera-LiDAR perception module to support environmental understanding and navigation. It operates without external communication links or pre-existing map information, incorporates real-time localization correction, and is designed for computational efficiency.
	
	The system was designed for operation in remote, low-traffic environments, characterized by short route segments (less than 3 km) and vehicle speeds of up to 50 km/h, and was validated on a simulated closed test track built to reproduce these conditions, while maintaining computational efficiency suitable for resource-constrained platforms.
	
	To support autonomous operation under degraded conditions, the system integrates terrain and hazard detection, illumination-independent lane and drivable-area estimation, and adaptive speed control based on the characteristics of the traversable path, including its curvature and width.
	
	The core contribution of AutoNav in BLUE lies in its $Triple\; no\; GIM$ principle (No GPS, No Internet, No Map during operation ), which enables a self-contained navigation paradigm: the method operates at runtime without GPS, network connectivity, or maps during operation, navigating solely along a previously acquired two-dimensional waypoint trajectory.
	
	This approach reduces dependency on external infrastructure and provides a resilient foundation for autonomous operation in environments where conventional navigation assumptions may not hold.
	
	The remainder of this paper is organized as follows: Section 2 reviews the state-of-the-art in the literature. Section 3 details the proposed AutoNav in BLUE system. The experimental work, including implementation details and evaluation metrics, is presented in Section 4. Section 5 presents the results and Section 6 provides concluding remarks and future work.
	
	\vspace*{-3mm}
	\section{Related Work}
	\noindent \label{sec:RelatedWork} 
	\vspace*{-3mm}
	
	This section provides an overview of the state-of-the-art autonomous software stack systems discussed in the literature, categorized by their architectural approaches.
	
	Several autonomous navigation systems rely on prior environmental representations to support localization and navigation. Examples include 3D map-based frameworks \cite{kato2018autoware}, which exploit static infrastructure elements such as traffic lights, road signs, lane markings, and color-coded lanes, as well as approaches that perform localization through matching against pre-recorded point clouds \cite{anwar2019autonomous}. While these methods have demonstrated promising results, they often require computationally intensive localization procedures. In particular, point-cloud matching in large-scale three-dimensional environments may result in processing times exceeding 100 ms, making real-time operation challenging at vehicle speeds above 30 km/h and increasing the load on onboard computational resources. These approaches are predominantly based on LiDAR sensing, although radar-based navigation systems have also been proposed for urban driving scenarios \cite{ziegler2014making, franke2013making, dickmann2014making}.
	
	Other researches focused on DL modules as part of an automated system to be more resilient during GPS data outages \cite{wang2024online}, however, these modules only function if the outage occurs mid-operation. The module is not designed for use from a stationary state without prior positional data, thus being unsuitable for fallback operation.
	
	To address the limitations associated with individual sensing modalities, several autonomous driving systems have adopted multi-modal sensor fusion strategies that combine complementary sources of environmental information \cite{thrun2006stanley,urmson2008autonomous}.
	The approaches presented in \cite{hussein2016autonomous} and \cite{marin2019icab} employ lightweight sensor-fusion architectures on a golf-cart platform; however, their operation is limited to controlled and closed-campus environments.
	Autonomous operation in pedestrian-rich environments has also been addressed through modular and scalable software architectures. The framework proposed in \cite{ochs2024one}, for instance, facilitates the integration of interchangeable localization, perception, planning, control, and safety modules, thereby improving flexibility compared with conventional task-specific systems. However, the approach still relies on connectivity and map-based information, while its modular design introduces additional computational overhead that may restrict its applicability in infrastructure-independent operating scenarios.
	
	
	Despite these advances, existing approaches rarely address autonomous operation under fully infrastructure-independent conditions. This limitation motivates the investigation of navigation frameworks specifically designed for self-contained operation, where autonomy must be maintained without relying on external support mechanisms.
	
	\begin{table*}[tp]
		\centering
		\caption{ Comparison of system capabilities between MapLite, AutoNav in CLUE and the proposed AutoNav in BLUE navigation systems }
		\label{tab:nav-comparison}
		\resizebox{0.85\textwidth}{!}{%
			\begin{tabular}{p{2.5cm} p{5.5cm} p{5.5cm} p{5.5cm}}
				\toprule
				\textbf{Aspect} & MapLite & AutoNav in \textbf{CLUE} & \textbf{AutoNav in BLUE} (Proposed) \\
				\midrule
				\addlinespace
				Target environment & Rural / unmapped public roads, often single lanes & Closed campuses, low-speed unstructured environments  & \textbf{Marked / unmarked} roads (detected by LiDAR-Camera fusion) \\
				\addlinespace
				Max operating speed & 32 km/h  & 10 km/h  & \textbf{50} km/h \\
				\addlinespace
				Localization requirements & Sparse topometric map (OpenStreetMap), GPS used for initialization only; Wheel encoder and IMU odometry & Fully offline waypoint following with a roughly estimated start (heading tolerance \textless 1 degree, radius tolerance \textless 1.5 meters), LiDAR odometry&  Fully offline waypoint following with a roughly estimated start (heading \textbf{tolerance \textless 4 degrees, radius tolerance \textless 5 meters}); LiDAR odometry \\
				\addlinespace
				Main sensors & LIDAR to segment the road and map registration with OSM using odometry & LiDAR sensor for obstacle/pedestrian detection; Odometry & \textbf{LiDAR-Camera} fusion for obstacle/pedestrian detection; LiDAR odometry \\
				\addlinespace
				Path planning & Variational path planner in the vehicle frame, local navigation goals & Local reactive planning within the perception module & Local reactive planning within the perception module; \textbf{dynamic road safety adjustment, etc ...}  \\
				\addlinespace
				Full system Execution Time (milliseconds) & Road Segmentation module only: 190ms & Full System: 70 ms & Full System: \textbf{sub 20 ms} \\
				\addlinespace
				Perception Execution Time (milliseconds) & Road Segmentation module only: 190ms & 25 ms & \textbf{ \textless 10 ms} \\
				\addlinespace
				Hardware & Laptop with an i7 Processor & Laptop with an i7 Processor & Laptop with an i7 Processor \\
				\bottomrule
			\end{tabular}
		}
	\end{table*}
	
	\begin{table*}[tp]
		\centering
		\caption{ Module Comparison between MapLite, AutoNav in C-L-U-E and the proposed AutoNav in BLUE navigation systems, as well as their requirements. }
		\label{tab:nav-comparison2}
		\resizebox{0.85\textwidth}{!}{%
			\begin{tabular}{>{\centering\arraybackslash}p{1.4cm} *{14}{>{\centering\arraybackslash}p{0.55cm}}}
				\toprule
				\textbf{Module} &
				\rotatebox{55}{\shortstack[l]{Illumination-\\invariant (camera)}} &
				\rotatebox{55}{\shortstack[l]{Drivable area\\seg./det.}} &
				\rotatebox{55}{Obstacle detection} &
				\rotatebox{55}{\shortstack[l]{VP-based\\drivable area split}} &
				\rotatebox{55}{\shortstack[l]{ No map required\\ during operation }} &
				\rotatebox{55}{\shortstack[l]{Dynamic VP-based \\ Lane det. }} &
				\rotatebox{55}{\shortstack[l]{Localization\\correction}} &
				\rotatebox{55}{\shortstack[l]{Curvature\\adaptation}} &
				\rotatebox{55}{\shortstack[l]{Road safety\\buffer}} &
				\rotatebox{55}{Lane changes} &
				\rotatebox{55}{\shortstack[l]{No GPS initialization\\required}} &
				\rotatebox{55}{\shortstack[l]{Sharp turn\\compensation.}} &
				\rotatebox{55}{\shortstack[l]{No previous\\traversals required}} &
				\rotatebox{55}{\shortstack[l]{Lane type\\det.}} \\
				\midrule
				MapLite & $-$ & $\checkmark$ & $\checkmark$ & $-$ & $-$ & $-$ & $\checkmark$ & $-$ & $-$ & $-$ & $-$ & $-$ & $\checkmark$ & $-$ \\
				\addlinespace
				\textbf{AutoNav in CLUE} & $-$ & $\checkmark$ & $\checkmark$ & $-$ & $\checkmark$ & $-$ & $-$ & $-$ & $-$ & $-$ & $\checkmark$ & $-$ & $-$ & $-$ \\
				\addlinespace
				\textbf{AutoNav in BLUE} (Proposed) & $\checkmark$ & $\checkmark$ & $\checkmark$ & $\checkmark$ & $\checkmark$ & $\checkmark$ & $\checkmark$ & $\checkmark$ & $\checkmark$ & $\checkmark$ & $\checkmark$ & $\checkmark$ & $-$ & $\checkmark$ \\
				\bottomrule
			\end{tabular}%
		}
	\end{table*}
	
	As an alternative to map-based navigation, numerous studies have explored map-less approaches based on real-time perception. A prominent research direction employs camera-based systems to extract navigational information from roads \cite{broggi1995vision, zhang2009efficient, alvarez2008illuminant}, road boundaries \cite{seo2014detection}, and lane markings \cite{liu2008vision, aly2008real}. Some conventional camera-based lane detection methods often rely on perspective transformations to generate a Bird's-Eye View (BEV) representation prior to lane extraction \cite{haque2019computer,zhang2023lane}. Despite their effectiveness, these approaches remain vulnerable to variations in lighting conditions and scene complexity, which can adversely affect perception performance in dynamic environments.
	
	Beyond camera-based solutions, LiDAR has also been employed to identify traversable regions and support map-less navigation \cite{ort2018autonomous}. While these approaches can provide robust geometric information, many still rely on environmental features such as lane markings or other local landmarks, limiting their transferability across diverse operating environments. To bridge the gap between map-based and map-less navigation, hybrid approaches have also been proposed. For example, the framework presented in \cite{ort2019maplite} combines online map information with local perception to support navigation in semi-structured environments. Although effective, such systems continue to depend on positioning, connectivity, and computationally intensive processing pipelines.
	A different direction was explored in \cite{sabry2024autonav}, which introduced a low-cost autonomous navigation system deployed on a golf-cart platform. The framework combines local perception and path-planning capabilities to detect pedestrians, poorly visible pavements, and uncommon obstacles in crowded environments. By avoiding reliance on detailed environmental maps, the system represents a lightweight alternative to more infrastructure-dependent approaches. However, its operational domain is restricted to low-speed navigation (10 km/h) on narrow roads with physically defined boundaries, such as raised curbs, and over short distances (less than 500 meters). Furthermore, the exclusive use of LiDAR sensing and a processing rate of approximately 14 FPS limit its applicability to wider urban environments and higher-speed operation.
	
	Overall, existing map-less and hybrid navigation systems illustrate the trade-offs between environmental independence, sensing robustness, computational requirements, and operational scalability. While substantial progress has been achieved, relatively few approaches have addressed autonomous navigation under infrastructure-independent conditions while simultaneously supporting real-time operation, multi-modal perception, and deployment beyond very low-speed scenarios.
	
	To address this gap, this paper introduces AutoNav in BLUE, a lightweight multimodal infrastructure-independent autonomy framework. The distinguishing feature of the proposed approach is the $Triple\; no\; GIM$ principle ( No GPS, No Internet, No Map during operation ), which enables autonomous operation without dependence on external positioning, communication, or pre-existing environmental representations. The main contributions of this work are: (i) a waypoint-driven autonomy framework designed for infrastructure-independent operation, (ii) an efficient multimodal perception and localization architecture capable of operating in environments with irregular or unstructured drivable-area boundaries, without solely relying on conventional lane markings, and (iii) the experimental validation of autonomous navigation in remote, low-traffic simulated environments while maintaining computational efficiency suitable for resource-constrained platforms.

	\vspace*{-2mm}
	\section{AutoNav in BLUE}
	
\begin{figure*}[]
		\centering
		\includegraphics[width=1.0\textwidth]{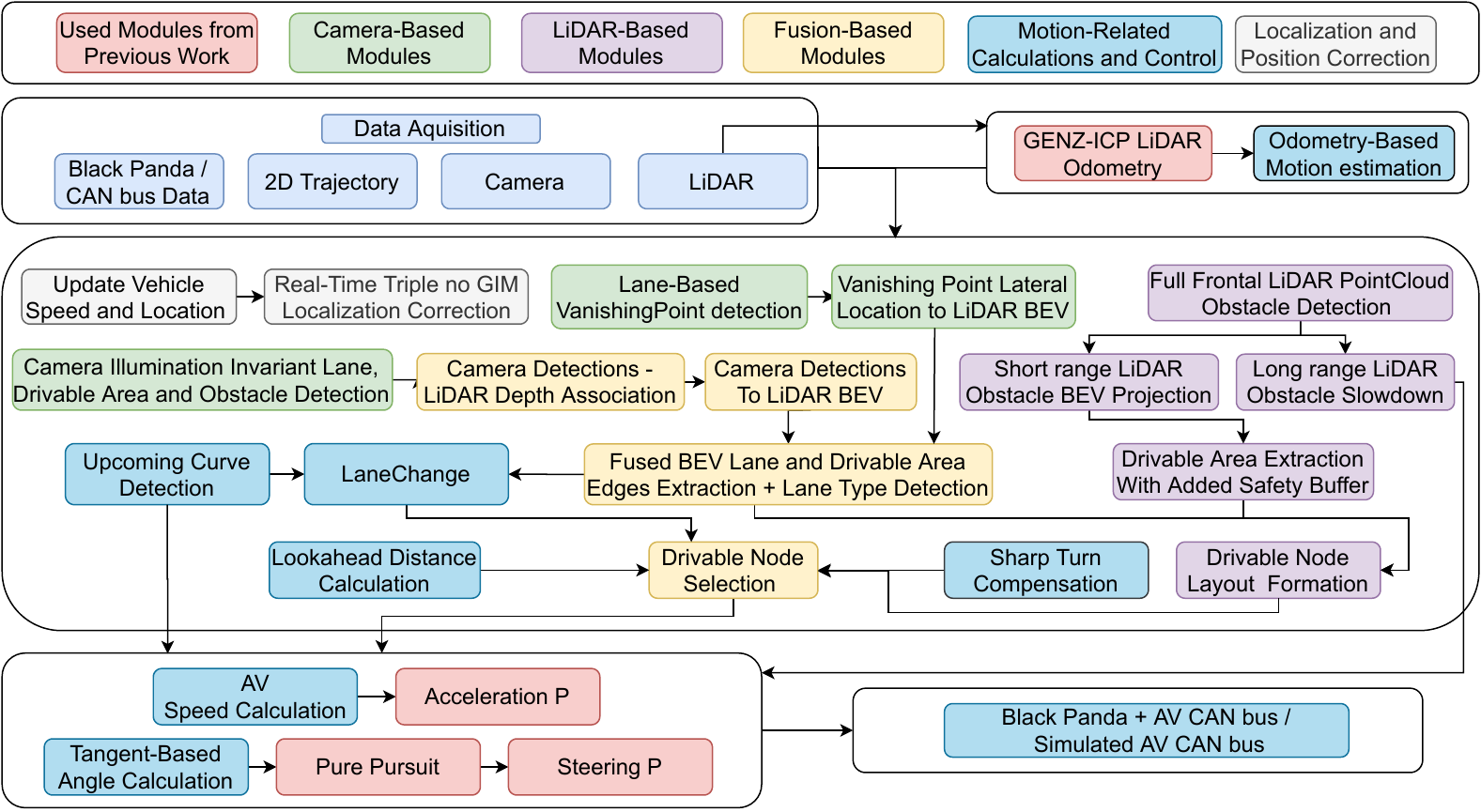}
		\caption{The figure presents an overview of the proposed AutoNav in BLUE architecture. One simulated Ouster LiDAR, a simulated Logitech C920 camera and the speed information from the CAN bus are used for sensory information input alongside the global 2D trajectory route as aforementioned. The data from the LiDAR and the camera are used with the perception modules until the drivable area and the corresponding drivable nodes are created. The data from the GENZ-ICP odometry algorithm for real-time motion estimation is used in parallel to update the location based on a $Triple\; no\; GIM$ scenario. The motion estimation and localization compensation is fused with the output from local perception to select the best suited nodes to derive the heading, based on the tangent-based calculation. The heading angle and speed are then processed by two Proportional (P) controllers, which generate the lateral and longitudinal control commands for the AV, respectively. }
		\label{fig:path_map}
	\end{figure*}

	\noindent This section outlines the principal components of the proposed AutoNav in BLUE software stack. The flow of the software stack can be seen in Figure~\ref{fig:path_map}, wherein sensor data, comprising inputs from a single simulated Ouster LiDAR, a simulated Logitech C920 camera, and speed information, are integrated alongside the global 2D trajectory route.
	The LiDAR and camera data are processed through perception modules to create the drivable area. Concurrently, the GENZ-ICP odometry algorithm provides motion estimation, updating the vehicle's position under a $Triple\; no\; GIM$ scenario. The motion estimation and localization compensation outputs are subsequently fused with local perception data to identify the optimal nodes for heading calculation, employing a tangent-based approach. The derived heading angle, in conjunction with the velocity input, is then supplied to two Proportional (P) controllers, which generate the final command signals for the AV.

	The proposed stack addresses critical challenges by:
	\begin{itemize}
		\item Compensating for incorrect initial localization in dead reckoning scenarios during complete communication blackouts without prior GPS information,
		\item Operating in environments where road edges and markings are visible to either LiDAR or camera, requiring the presence of only one of the following features: lanes, structured environments with pavements, color differences between the road and the surrounding environments,
		\item Incorporating illumination-invariant modules to mitigate the effects of varying lighting conditions,
		\item Supporting speeds ranging from standstill to 50 km/h,
		\item Dynamically adapting to trajectory curvature, environmental elements and other road users.
	\end{itemize}
	
	The proposed navigation stack integrates several newly developed modules with two methods previously published: an illumination-invariant image processing method and a generic LiDAR-based obstacle detection algorithm. It also incorporates established techniques, including Pure Pursuit, P control, GENZ-ICP, and sliding-window filters. These algorithms have been adapted to improve computational efficiency and support deterministic, infrastructure-independent operation within the system's ODD. Figure \ref{fig:path_map} provides an overview of the navigation stack, while Table \ref{tab:nav-comparison2} identifies the components derived from previous work and components that are new compared to systems operating under broadly comparable conditions. The individual modules are described in greater detail in the following subsections.
	
	The full system achieves an average execution time sub 20 ms. It targets remote, low-traffic operating environments and relies on a minimal set of inputs, namely vehicle speed from the CAN bus, camera and LiDAR data, odometry, and a locally provided two-dimensional waypoint trajectory. This reduced dependency footprint simplifies deployment and supports operation across a range of platform configurations. 
	
	Tables \ref{tab:nav-comparison} and \ref{tab:nav-comparison2} compare the proposed navigation stack with its predecessor and MapLite, highlighting the modules introduced in the proposed approach.
	
	\vspace*{-2mm}
	\subsection{System Inputs}
	
	The proposed system employed a simulated camera operating at 30 frames per second (FPS), configured to replicate a Logitech C920, a simulated 64-channel LiDAR sensor, configured to replicate an Ouster OS2, and vehicle speed measurements obtained from the simulation platform 3DCoAutoSim. This sensor configuration enabled autonomous navigation in environments where the boundaries of traversable areas could be reliably detected.
	
	In addition, the framework required a locally available two-dimensional reference trajectory together with a reliable odometry module for localization. To this end, the GENZ-ICP odometry approach \cite{lee2024genz} was adopted due to its demonstrated performance within the considered operational domain. The reference trajectory could be obtained from prior odometry-based traversals or extracted from topological map sources, such as offline OpenStreetMap data \cite{OpenStreetMap}, prior to navigation.
	
	\vspace*{-5mm}
	\subsection{ Trajectory Selection}
	
	
	The reference trajectory consisted of any sequence of two-dimensional waypoints, provided that the initial position of the autonomous vehicle was approximately aligned with a known reference location, such as a road sign, building, or intersection. Waypoint coordinates were expressed in a local metric coordinate system in meters and were loaded via OpenCV as a 2D array. Alternatively, the approach presented in \cite{sabry2024autonav} was adopted, whereby a route was selected from an offline topological map and subsequently converted into a waypoint-based trajectory for processing by the proposed framework.
	
	
	\vspace*{-5mm}
	\subsection{Perception}
	The perception module of the proposed system uses both LiDAR and Camera to ensure robust operation.
	
	\subsubsection{LiDAR-Based Perception}
	
	A LiDAR-based obstacle detection module was employed to identify obstacles and road boundaries that might affect vehicle navigation. For this purpose, a 64-layer LiDAR sensor was mounted centrally on the roof of a simulated autonomous vehicle, following a configuration similar to that of the JKU-ITS research vehicle described in \cite{certad2022jku}. Operating in parallel with the camera-based perception system, the LiDAR provides additional information for obstacle and curb detection, thereby enhancing the reliability of drivable-area estimation. Due to its lightweight implementation, the module imposed only a minimal computational burden, achieving execution times of approximately 1 ms when using the 64-layer LiDAR sensor.
	
	
	The generated point cloud further supports comprehensive environmental monitoring, providing 360 degree coverage of the vehicle surroundings. In the considered operational domain, the system was able to detect both static and dynamic obstacles within a range of approximately 4-50 meters, contributing to robust obstacle avoidance and safe trajectory following.
	
	To support local navigation and maneuver planning, the processed LiDAR detections were transformed into a BEV grid representation comprising 480 × 480 pixels and covering an area of 20 × 20 meters. The ego vehicle was located at the bottom center of the grid, providing a reference frame for short-range obstacle assessment during lateral maneuvers. 
	
	
	Beyond the 20 meter region used for local lateral control, the system also evaluated obstacles and road-edge detections within a narrow corridor centered on the vehicle trajectory (2.25 meters wide, corresponding to the vehicle width). Although a maximum sensing range of 80 meters was considered, experimental results indicated a maximum detection range of approximately 50 meters for larger objects.
	
	
%
	\subsubsection{Camera-Based Perception}
	
	Complementing the LiDAR-based obstacle detection pipeline, a camera-based perception module was used for road-edge and drivable-area estimation. The first processing stage aimed to achieve robustness against illumination variations through the Laplacian Contrast Stretching approach introduced in \cite{sabry2025shadow}. The enhanced image representation was then used for edge extraction. A binary threshold was applied to identify features, which were subsequently refined by removing pixels with intensities above the mean value computed over the detected feature set.
	
\begin{figure*}
		\centering
		
		\includegraphics[width=0.9\textwidth]{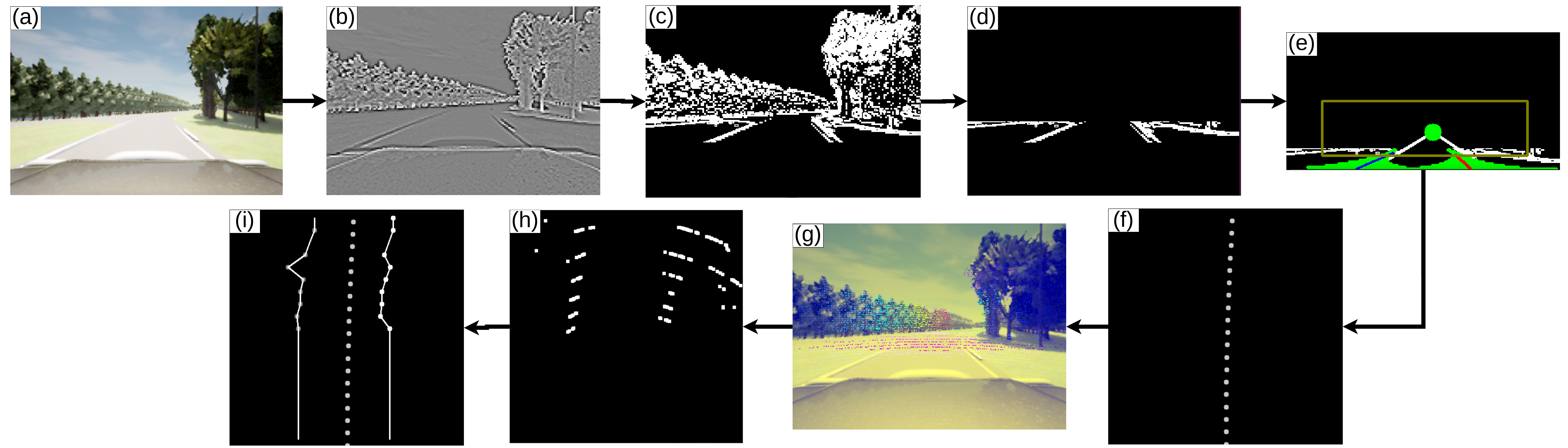}
		\caption{This figure illustrates the pipeline for projecting camera-detected lanes onto the LiDAR BEV. First, a raw RGB image is obtained from the camera (a), and an illumination-invariant representation is applied (b). Binary thresholding is then performed using the mean value of the illumination-invariant image to produce the initial drivable area mask (c). The image is subsequently cropped to remove the sky and vehicle bonnet, to reduce noise (d), after which a dashcam-view sliding window is applied (e). The sliding window updates the vanishing point location, which is then translated into a line in the LiDAR BEV representing the left and right sides of the drivable area (f). The drivable area mask from (c) is associated with the LiDAR data through projection and back-projection of LiDAR points (g and h, respectively). Finally, the projected camera edges in the BEV are used to extract the lane/drivable area boundaries (i).}
		\label{fig:camLidarBEV}
	\end{figure*}

	
	This thresholding strategy was adopted because bright scene elements, such as lane markings, appear as dark features in the Laplacian Contrast Stretching representation. The resulting image was subsequently normalized and used to extract lane and road-edge information, as illustrated in Figure~\ref{fig:camLidarBEV} (a)-(c).
	
	The second stage focused on drivable-area detection using the Cb channel of the YCbCr color space. A binary mask was generated by retaining pixels below the mean image intensity, followed by Sobel edge detection \cite{vincent2009descriptive} to identify drivable-area boundaries. The masks obtained from both stages were then combined to produce the final perception output. To improve continuity and reduce sparsity caused by fragmented lane or road-edge detections, information from two consecutive frames was integrated.
	
	\subsubsection{Camera-LiDAR Fusion Perception}
	
\begin{figure}
		\centering
		\includegraphics[width=0.7\linewidth]{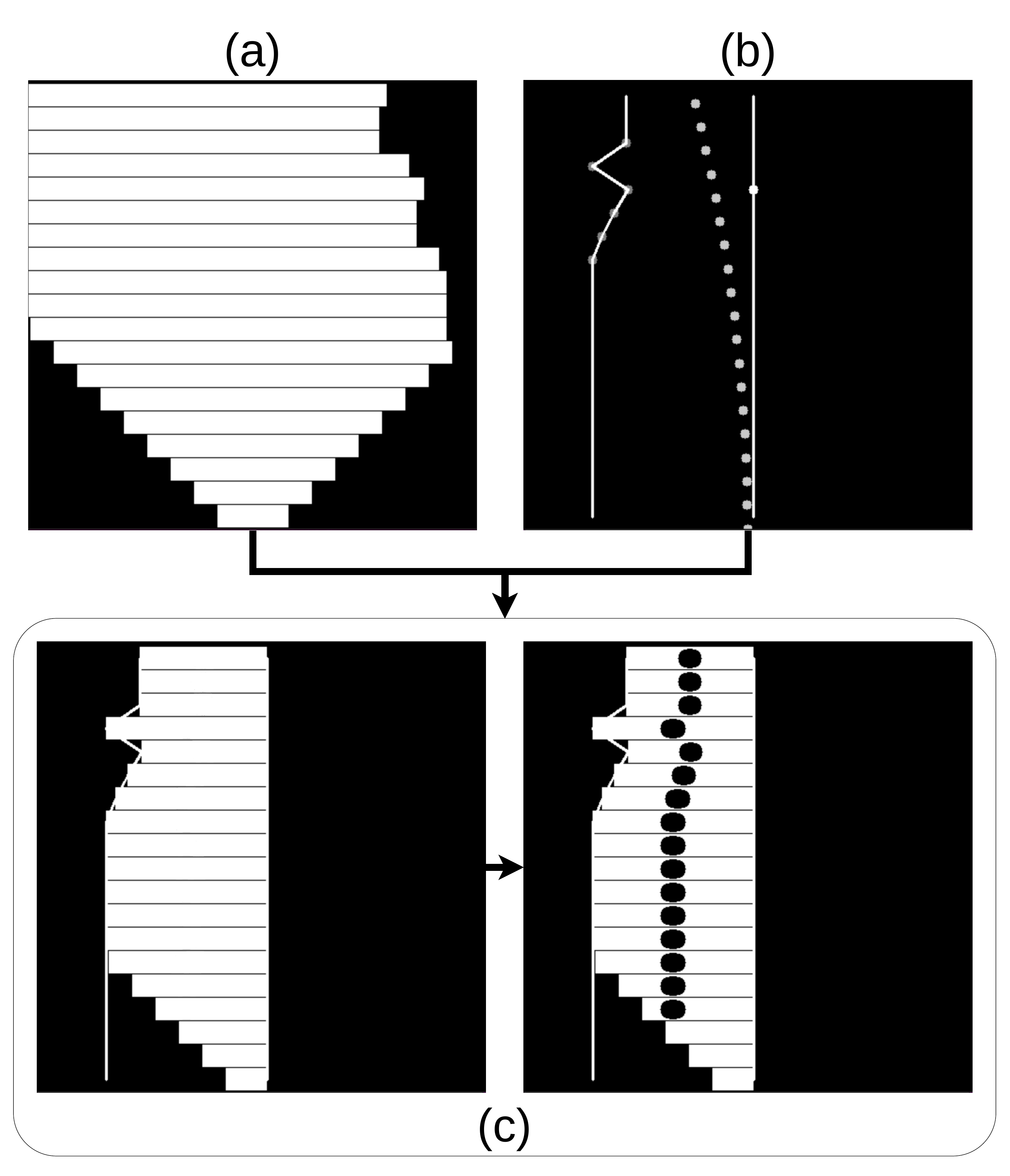}
		\caption{This figure illustrates the pipeline for fusing camera and LiDAR drivable areas. In (a), the drivable area generated from the LiDAR and  the Lanes detected from the Camera-LiDAR fusion (b). Following drivable area extraction, the lane edges are used to crop the LiDAR drivable area, and the available drivable nodes within this region are calculated, as illustrated in (c).}
		\label{fig:camLidarEdgeProj}
	\end{figure}

	Building upon the aforementioned detection methods, obstacle detections were further fused to ensure robust operation across diverse scenarios. For obstacles and road edges, the LiDAR point cloud was projected onto the camera's drivable edges mask and back-projected into a BEV, with the binary mask edge locations represented in 3D, as shown in Figure~\ref{fig:camLidarEdgeProj}. The BEV, comprising LiDAR detections, served as the primary drivable area and was subsequently refined using edges and lanes detected from the camera-based BEV. Additionally, the system incorporated a vehicle detection module employing the YOLOv4 classification algorithm \cite{bochkovskiy2020yolov4}; the resulting bounding boxes were associated with LiDAR points and back-projected into the BEV view. These modules were activated when needed.
	
	\begin{figure}
		\centering
		\includegraphics[width=0.9\linewidth]{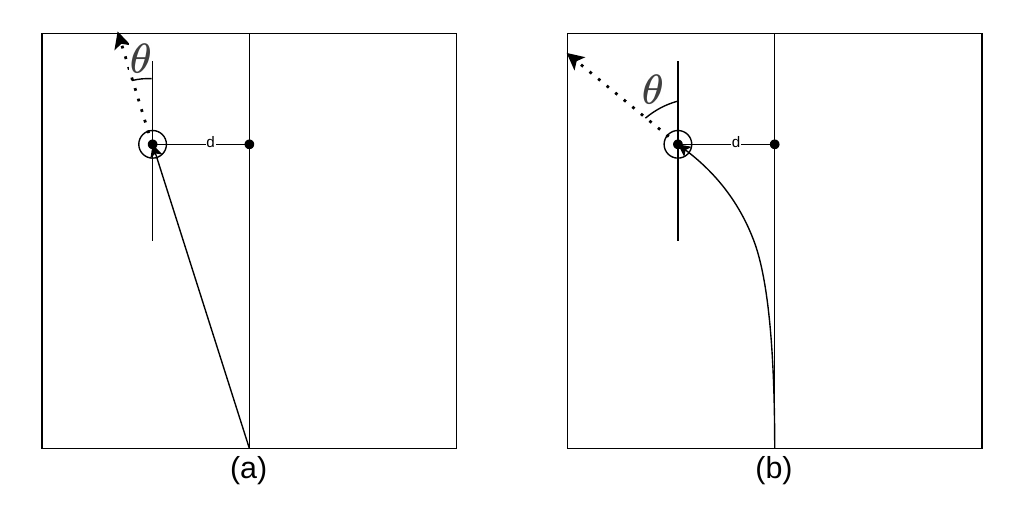}
		\caption{ This figure presents the difference between the usage of a direct steering angle (a) compared to the tangent calculation approach (b). As illustrated the $\theta$ in (b) is more sensitive to small angle changes, which makes sharp curve traversals by the AV easier. This angle is then passed on to a Pure Pursuit algorithm to calculated the final steering angle.}
		\label{fig:bezierVsNormal}
	\end{figure}

	\begin{figure*}
		\centering
		\includegraphics[width=1.0\textwidth]{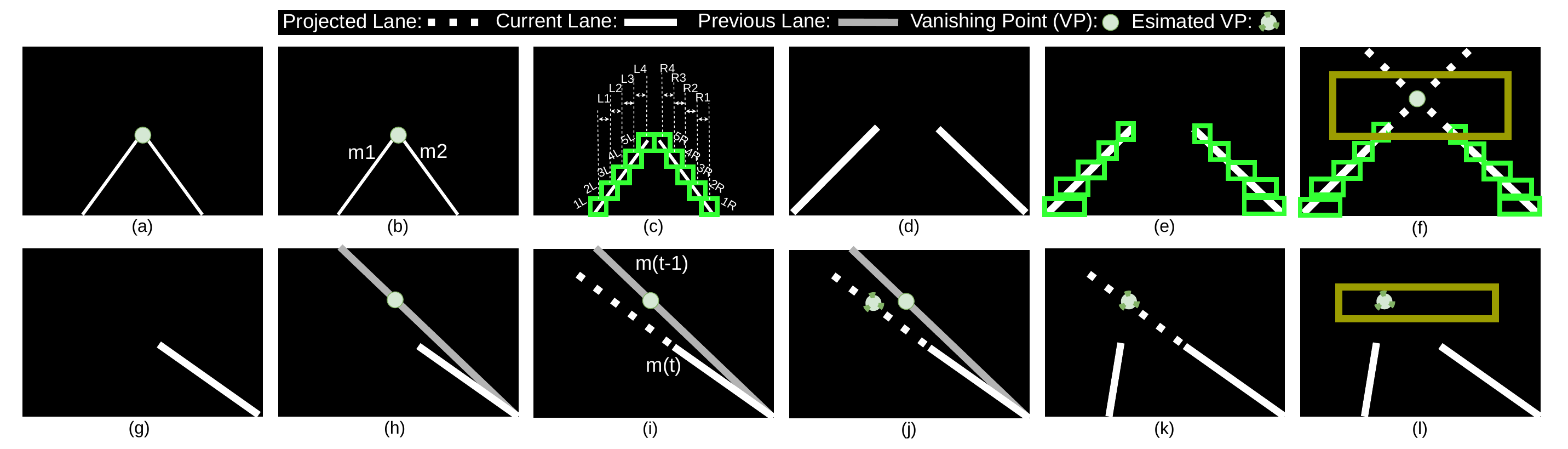}
		\caption{This figure illustrates the lane detection procedure as well as the VP detection. (a) shows the initialization of the VP with the default right and left lanes. The gradient of both lanes are calculated (b), then each lane is segmented using the number of windows to be used to obtain the new lateral centers in case of empty windows (c). Given two lanes in the image view (d), they are detected using the sliding windows (e), then the VP ROI with the full height ($40\%$) is used to check for validity (f). In case only one lane is in the camera view (g), the previous VP as well as the previous lane are used (h). The difference between the current and the previous gradients is obtained (i) and through Eq. \ref{eqn:vpEstimated}, the new VP is estimated (j), followed by the estimation of the missing lane (k). Finally, the new estimated VP is compared with a more restricted ROI (l).}
		\label{fig:laneCompensationDashCam}
	\end{figure*}
	
	\begin{figure}
		\centering
		\includegraphics[width=0.7\linewidth]{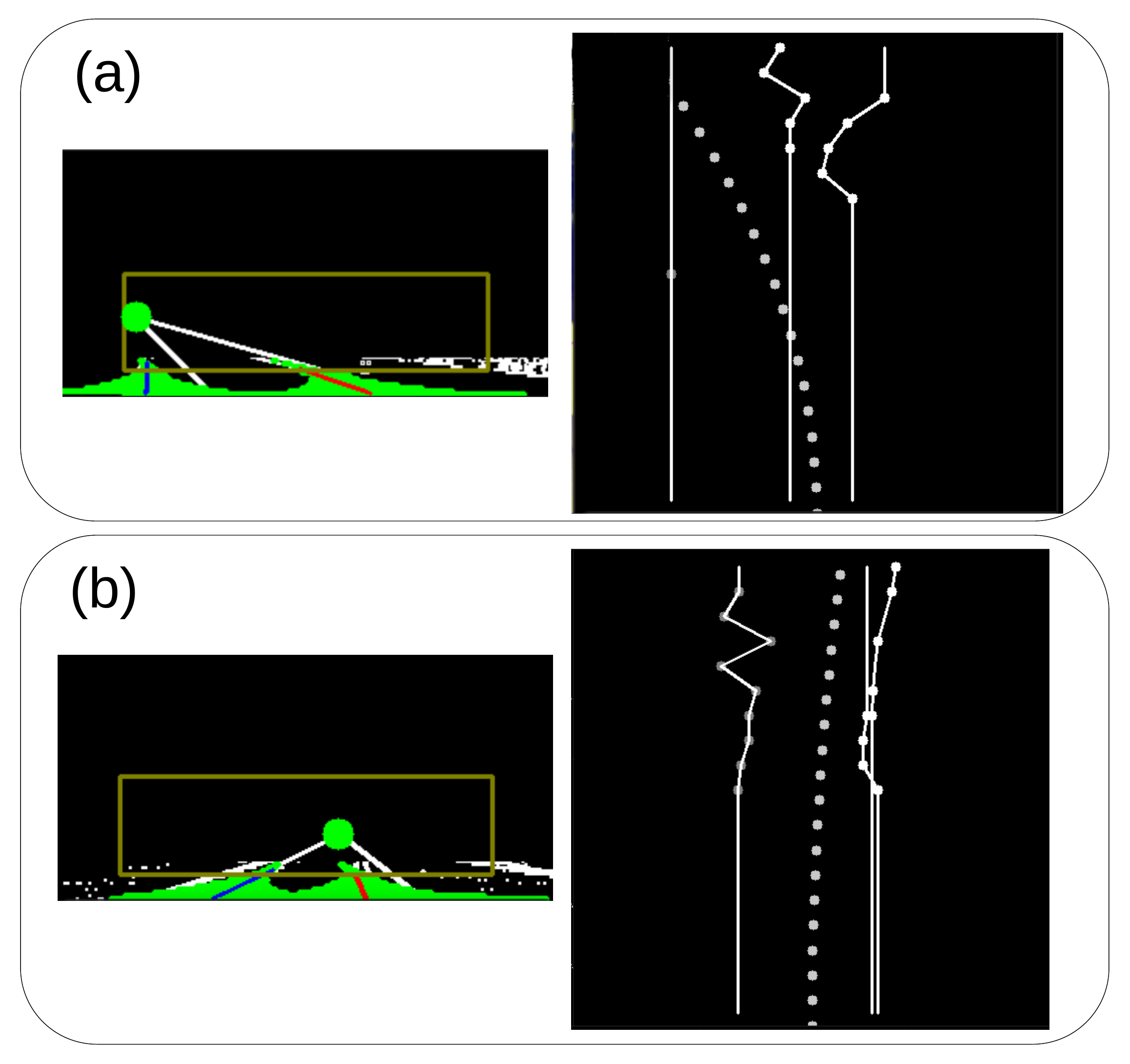}
		\caption{This figure illustrates the results of vanishing point-based drivable area splitting compared to conventional partitioning. In (a), the road makes a sharp left turn, with some right-lane points appearing in the left section of the image, as shown in the corresponding BEV representation. With equal left-right partitioning of the drivable area, the AV would falsely detect part of the right lane as the left lane, resulting in veering off the drivable area. In (b), a right-turn scenario with gentler curvature is depicted.}
		\label{fig:dashCamBEV}
	\end{figure}
	
	\begin{figure*}
		\centering
		\includegraphics[width=0.85\textwidth]{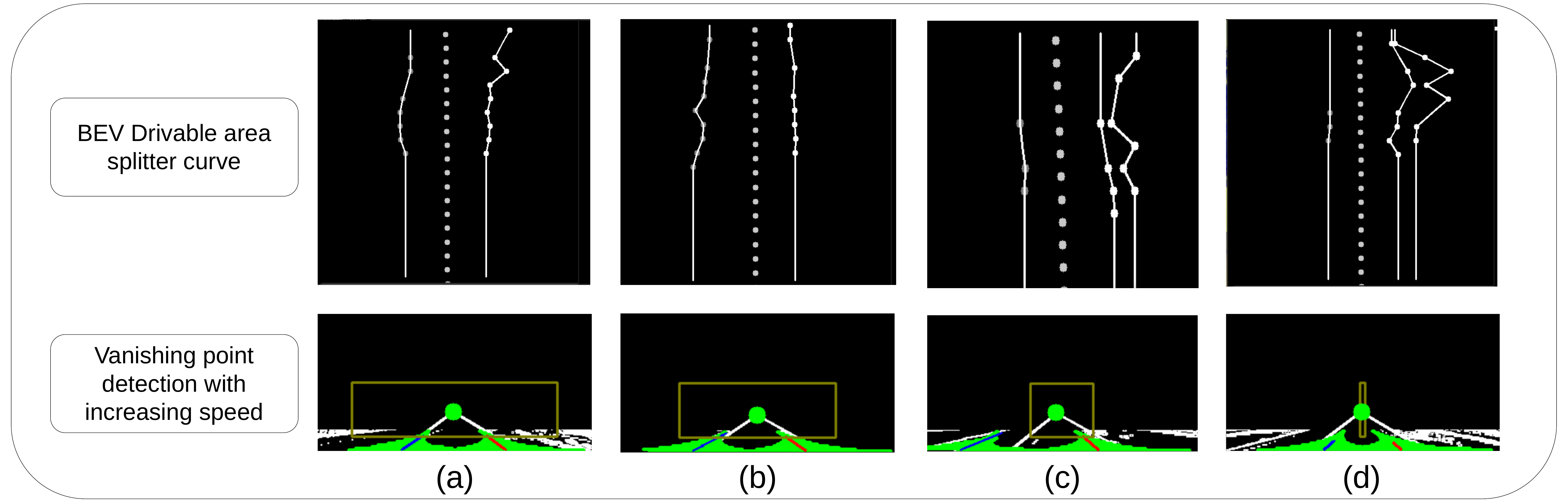}
		\caption{The figure shows the proposed dynamic vanishing point validation ROI. As the AV accelerates from a standstill (a) to the maximum set speed of 50 km/h (d), the validation ROI progressively narrows to restrict steering angles that could result in lateral accelerations exceeding the vehicle's stability limits at the corresponding speed, thereby reducing the risk of unstable behaviour. The corresponding BEV translation of the vanishing point location in the camera frame is shown in the first row to illustrate the effect of a narrow ROI at higher speeds. }
		\label{fig:dashCamVPSpeed}
	\end{figure*}

	The lane and drivable-area detection modules described previously provide reliable environmental perception under moderate road curvature. However, sparse lane observations and discontinuous road-edge detections may arise in sharp turns, particularly when relying on LiDAR measurements or fragmented lane markings. To improve robustness under these conditions, a camera-based sliding-window lane detection module was integrated with a Vanishing Point (VP) estimation framework.
	The approach operates directly on the dashcam image and first extracted lane markings using a sliding-window procedure. The detected lane segments were subsequently used to estimate the scene VP, which provided a compact representation of the road direction and curvature. At system initialization, the VP was placed at the center of the image and two reference lines were generated towards the quarter-width and three-quarter-width positions of the image frame. These reference lines were later used to estimate horizontal sliding-window displacements when lane segments were temporarily unavailable due to sparse detections or occlusions.
	As the sliding windows progressed towards the VP, their width was reduced to constrain the search region and improve lane association accuracy. This is particularly important because lane markings occupy progressively fewer pixels with increasing distance from the vehicle. During operation, the VP location was updated using a weighting factor of $\alpha$ = 0.2 as in Equation \ref{eqn:smooth}, thereby reducing abrupt fluctuations between consecutive frames. The chosen $\alpha$ value was based on the maximum speed considered in the experiments. A weighting factor greater than 0.2 resulted in excessively abrupt transitions in the VP position, whereas lower values led to overly slow adjustments.
	
	\vspace{-3mm}
	\begin{equation}
		\begin{split}
			vpX_{t} = vpX_{t-1} * (1.0 - \alpha) + ( newVPx * \alpha )  \\
			vpY_{t} = vpY_{t-1} * (1.0 - \alpha) + ( newVPy * \alpha ) 
		\end{split}
		\label{eqn:smooth}
	\end{equation}
	Where $vpX_{t}$ and $vpY_{t}$ are the updated VP location values, $vpX_{t-1}$ and $vpY_{t-1}$ are the previous VP location values and $newVPx$ and $newVPy$ are the values of the VP calculated in the current frame.
	
	The estimated VP was then projected into the BEV representation and used to guide drivable area generation. Specifically, its lateral position was converted into a normalized steering reference and combined with a target waypoint in the BEV to construct a quadratic Bézier curve \cite{bezier1972numerical}. The curve was generated using the ego vehicle position as the starting point, a target node as the endpoint derived from the vanishing-point estimate, and an intermediate control point. The resulting trajectory served as the centerline for drivable-area partitioning and enabled smooth navigation through curved road segments while maintaining stable vehicle guidance. Examples of the detected lanes, vanishing-point estimation, and resulting trajectories are shown in Figures \ref{fig:camLidarBEV}, \ref{fig:laneCompensationDashCam} and \ref{fig:dashCamBEV}.
	
	
	To further improve stability in the presence of noisy or intermittent lane detections, a region of interest (ROI) was introduced to constrain the valid range of VP estimates. In addition, both the ROI dimensions and the sliding-window parameters were adapted according to vehicle speed. As speed increased, the width of the VP validation region was reduced, limiting abrupt lateral shifts that could otherwise result in aggressive steering corrections. Similarly, the sliding-window width was adjusted based on the vertical position of the VP. When the VP moved lower in the image, indicating a tighter road curvature, the search region was expanded to accommodate larger lateral displacements of the lane boundaries. This adaptive strategy improved the robustness of lane tracking and trajectory generation across varying road geometries. Figure \ref{fig:dashCamVPSpeed} illustrates the resulting behavior.
	
	
	Furthermore, when one lane boundary was temporarily unavailable, its position was estimated using the remaining detected lane. Given the known previous VP location and the previous gradient of the detected lane, a new VP estimate could be derived from the difference between the current and previous gradients of the detected lane, under the assumption that the VP height remained constant as in Equation \ref{eqn:vpEstimated}:
	\vspace*{-1mm}
	\begin{equation}
		\begin{split}
			NewVanish_X = prevVanish_X - \\
			( prevVanish_Y *(gradT_0 - gradT_{-1}) )
		\end{split}
		\label{eqn:vpEstimated}
	\end{equation}
	
	Where the $NewVanish_X$ is the updated estimated x value for the VP, $prevVanish_X$ is the previous VP x value, $prevVanish_Y$ is the previous VP y value, and $gradT_0$ and $gradT_{-1}$ are the current and previous gradients of the line respectively. 
	
	To account for the uncertainty associated with the inferred lane boundary, the ROI used for VP validation was reduced. This mitigated the impact of noisy VP estimates on lane-tracking stability. Figure \ref{fig:laneCompensationDashCam} illustrates the sliding-window generation procedure together with the lane-compensation case and the corresponding restricted VP validation ROI.
	
	
	After extracting the BEV, it was combined with the previous frame to reduce data sparsity, as previously applied on the camera view. The BEV was split in a 20-layer section originating from the vehicle position in the BEV, representing the free area. These sectors were further cropped based on the detected edges / obstacles. Processing began from the vehicle's side and extended outward to the farthest layer. To account for occluded areas, where some sections lack detected edges / obstacles, the last known edge from earlier sectors was retained. Based on its location, subsequent sectors were cropped at the same point until new edges were detected. Each of the sectors were assigned a safety buffer zone from the edges as well as possible drivable nodes to select from. 
	
	
	To allow the number of candidate nodes in each section representation to be specified, the nodes were distributed equidistantly according to Equation \ref{eqn:nodeCount}.
	
	\begin{equation}
		N = 3 * int( abs( (x_{max} - x_{min} ) - (buffer_{S}*2) ) )
		\label{eqn:nodeCount}
	\end{equation}
	
	Here, $N$ is computed from the pixel range of the section delimited by $x_{max}$ and $x_{min}$. The safety buffer $\mathit{buffer}_{S}$ is defined as half the vehicle width, expressed in pixels (1.125 m $\times$ 24 px/m = 27 px). When lane boundaries are available from the aforementioned Camera-LiDAR lane-detection approach, they are used to further restrict the drivable area, ensuring sufficient clearance for the vehicle to safely navigate the road segment. Additional safety buffers are then enforced at the lane edges to maintain a centered vehicle position within the lane.
	
	The safety margin for each section of the Camera-LiDAR drivable area is set to 1.9 meters within a 4 meter wide lane, with 3.8 meters as the maximum safety margin in wider lanes, as determined by Equation \ref{eqn:pid11}. For a 4 meter wide lane, applying a 1.9 meter margin on each side restricts candidate nodes to a 0.2 meter wide band centred on the lane centreline $(4-(2*1.9)=0.2)$, thereby ensuring lane-centred vehicle positioning. The safety margin was empirically tuned in the test environment, where lane widths ranged from 3.9 to 10 meters.

	
	\begin{equation}
		\begin{split}
			roadRatio = min( 2.0, max( (width_{road} / 4.0), 1.0 ) ) \\ safetyOffset = 1.9 * roadRatio \qquad \qquad
		\end{split}
		\label{eqn:pid11}
	\end{equation}
	Where the $roadRatio$ represents the ratio of the current detected road compared to a minimum road width of 4 meters. The ratio is then multiplied by the minimum safety buffer of $1.9$ and is capped at 3.8 meters.
	\begin{figure}
		\centering
		
		\includegraphics[width=0.85\linewidth]{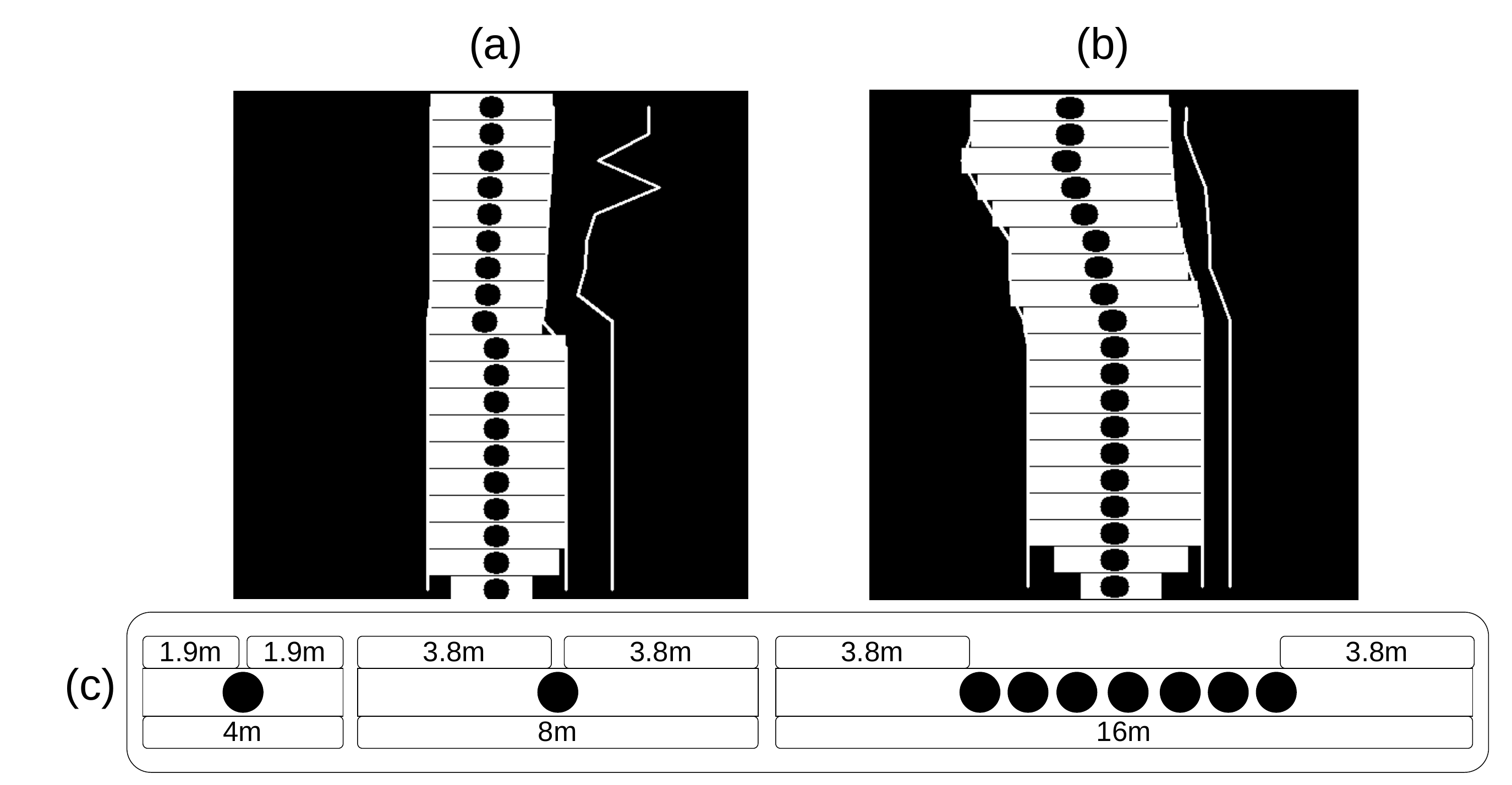}
		\caption{ The figure illustrates the drivable node assignment with a dynamic safety buffer. (a) shows the case where the road is narrow with a small safety buffer (1.9 meters). (b) shows the case where the drivable area is wider, and the safety buffer is scaled accordingly. In (c), the example shows the case where the drivable area section width exceeds the maximum assigned safety buffer, thus giving more nodes to choose from.}
		\label{fig:variable_offset}
	\end{figure}
	
	This approach significantly improved the vehicle’s ability to align its heading with the global path while maintaining an equidistant position from the leftmost and rightmost edges, which also enabled smooth traversal through curved roads. Figure \ref{fig:variable_offset} illustrates the drivable area safety buffer. 
	
	Furthermore, if the average range of the drivable area sections was less than 1 meter after applying the safety offsets and the road is detected to be a curve, the AV got a slowdown penalty for a more cautious traversal of this road segment.
	
	
	The AV used lanes and the drivable area to keep centered as aforementioned. In case an upcoming curve is detected in a multi-lane road, which indicated a road exit, the AV needed to change lanes accordingly to follow said exit. To handle this scenario, a module for lane type detection was employed. When a non-solid or discontinuous lane marking was detected in proximity to an upcoming curvature, the AV initiated a lane change maneuver in the corresponding direction, performing sequential single-lane transitions until reaching either a solid lane boundary or the drivable area edge. This maneuver was implemented by applying a 2.5 meter lateral offset toward the curve direction, with continuous monitoring of the AV's lateral displacement until the target offset was achieved. The lane type was determined by the percentage of the BEV segments detected in a lane from all the segments of one side (20 segments per side).

	\subsubsection{Curve Slowdown}
	
	The reference 2D trajectory was constantly analysed for curvature to ensure safe operation. When the AV's maximum speed was set to 50 km/h with no obstacles present, the vehicle traversed the curvature at full speed, resulting in an unsafe curve traversal, which lead to safety-critical scenarios, particularly on dual-direction roads. Thus, an active sliding window was applied ahead of the AV's position on the 2D trajectory points, based on the lookahead distance. The points within this sliding window had their cumulative relative angles calculated. Given that the summation exceeded a predefined threshold at a specific waypoint, the distance to the said waypoint was computed, and the vehicle decelerated proportionally to the curvature sharpness. As soon as the accumulated angle in the window dropped below the designated threshold, the AV accelerated back to its maximum defined speed. To ensure consistent curvature estimation, the proposed system evaluated the spacing between consecutive waypoints along the 2D trajectory. When the distance exceeded 1 meter, intermediate points were interpolated to achieve more uniform waypoint spacing. Equations \ref{eqn:2}, \ref{eqn:3}, \ref{eqn:4} were used on each two consecutive points in the curvature window:
	
	\begin{equation}
		\text{arcLength} = \frac{\text{euclideanDistance} \times \left(\text{ abs(angleRelative) } \right)}{2* \sin\left(\frac{\text{ abs(angleRelative) }}{2}\right)}
		\label{eqn:2}
	\end{equation}
	Where the $euclideanDistance$ is the distance and the $angleRelative$ is the relative angle between two waypoints. The $arcLength$, which is also the  was calculated using the aforementioned equation to get the $radius$ as in Equation \ref{eqn:3}.
	The relative angle is computed, using simple trigonometry between each pair of consecutive points in the aforementioned sliding window, extracted from the 2D xy trajectory. This computation deliberately excludes ego motion, since its purpose is to characterize the curvature of the path segment to be followed. The local calculations therefore begin at the first point whose distance along the path exceeds the distance traveled by the ego vehicle, as measured by odometry.
	
	\vspace*{-2mm}
	\begin{equation}
		\text{ radius } =
		\begin{cases}
			\left| \dfrac{\text{arcLength}}{\text{angleRelative}} \right|
			& \text{if } \text{angleRelative} \neq 0 \\
			\infty & \text{otherwise (straight path)}
		\end{cases}
		\label{eqn:3}
	\end{equation}
	\begin{equation}
		\text{ curvature } =
		\begin{cases}
			\dfrac{1}{\text{radius}}
			& \text{if } \text{radius} \neq \infty \\
			0 & \text{otherwise (straight path)}
		\end{cases}
		\label{eqn:4}
	\end{equation}

	The curvature and angular changes between consecutive points were accumulated within a sliding window. If the accumulated angular change exceeded a predefined threshold, the target speed was calculated using the curvature as shown in Equation \ref{eqn:slowCurve}:
	\vspace*{-3mm}
	\begin{equation}
		\text{maxSpeedRatio} = \min\left(\max\left(\frac{ \sqrt{\frac{\text{max\_lateral\_accel}}{\text{curvature}}} }{maxSpeed}, 0.0\right), 1.0\right)
		\label{eqn:slowCurve}
	\end{equation}
	Where $max\_lateral\_accel$ is a constant, $curvature$  is the accumulated curvature of the sliding window points from Eq. \ref{eqn:4} and $maxSpeed$ is the top speed of the AV. $maxSpeedRatio$ is then used to scale the final speed to be sent to the AV.
	
	\begin{figure}
		\centering
		\includegraphics[width=0.8\linewidth]{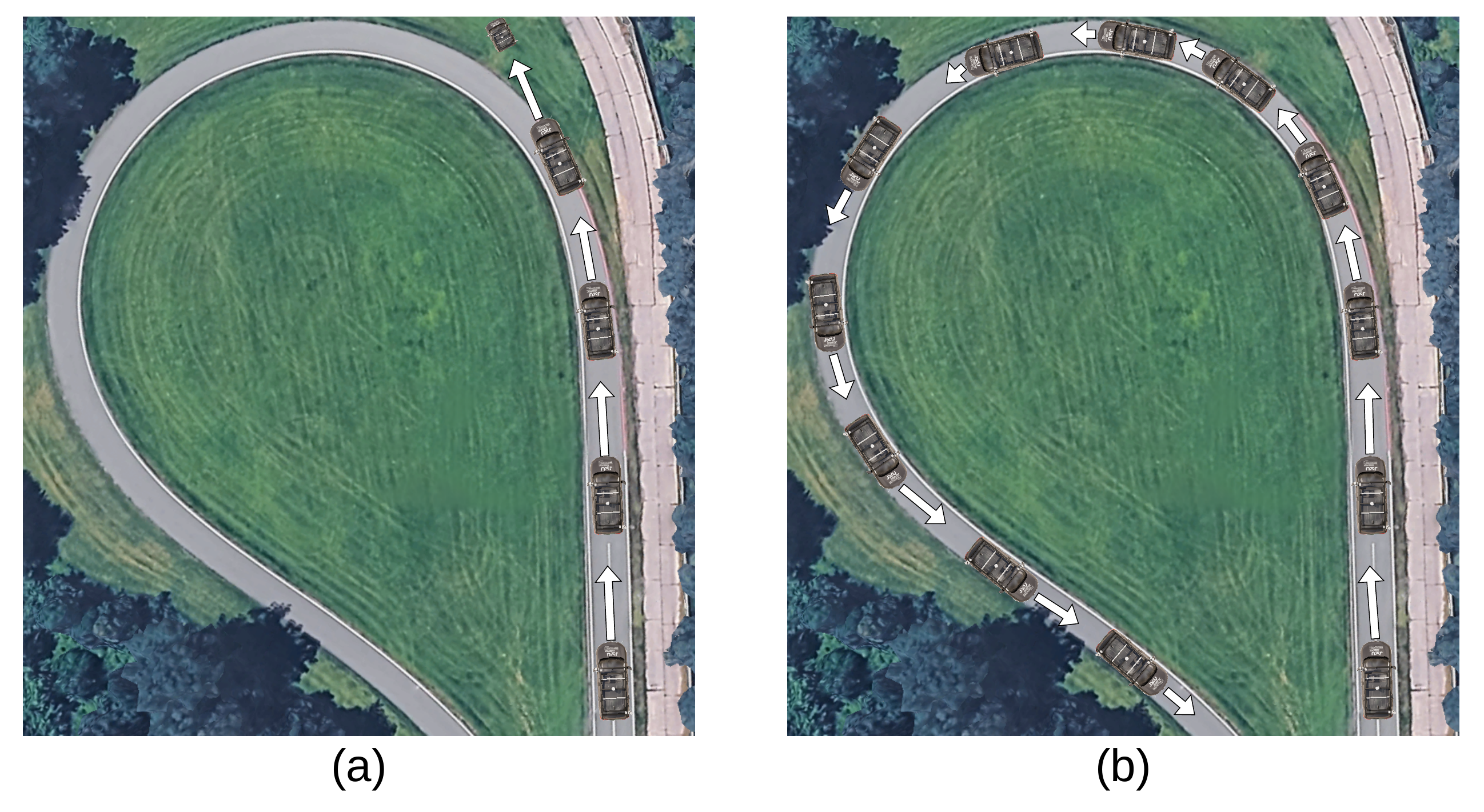}
		\caption{ The figure illustrates the effect of the curve slowdown module on curved roads. Without prior knowledge of curve location from the 2D trajectory, the vehicle fails to maintain lane-keeping through the narrow and sharp turns, where the speed magnitude, indicated by the white arrow in front of the AV, remains excessive (a). When curve location is incorporated, the AV decelerates with sufficient advance time to enter the curve safely and subsequently accelerates as the road curvature ahead decreases (b). }
		\label{fig:curveSlow}
	\end{figure}
	\vspace*{-2mm}
	\subsection{Vehicle motion estimation}
	After selecting the 2D trajectory to be followed, with each waypoint x and y values defined in meters, the 2D trajectory served as a reference for the AV, guiding it towards the final waypoint. In order to know the location with respect to this trajectory, the vehicle's motion must be estimated in real time. Additionally, the system must identify the node to return to after maneuvering around dynamic or static obstacles.
	For this purpose, LiDAR odometry, based on the work of \cite{lee2024genz}, was selected to estimate the vehicle's motion. This is accomplished by using odometry translation and rotation data, then transforming the path relative to the vehicle's frame. This estimated the location of the AV with respect to the reference path, which allowed the user to visualize the path and enabled the vehicle to determine its next goal point. Subfigure (a) in Figure \ref{fig:fullsystemDrivable} shows the position of the AV with respect to the global path.
	
	\vspace*{-4mm}
	\subsection{Trajectory-based Real-time Localization Correction}
	
	After obtaining the drivable area, as well as estimating the vehicle motion, a real-time localization correction module was applied as described below.
	Once an AV was positioned at the starting point, the correction module was initialized. The inputs consisted of two history sliding windows: one contained the past $N$ 2D trajectory points, and the other sliding window contained the past odometry points. 
	As the AV moved, it centered itself within the drivable area / lane, if available using the aforementioned perception modules. Given the expected inaccuracies in the initial positioning, as the vehicle moved, the original reference trajectory became obsolete.
	
	To address this, it is essential that the AV is in a stable motion state, such as moving in a straight-line. The previously mentioned history sliding windows were used to detect this state. For the past $N$ entries in the sliding windows corresponding to the global trajectory and odometry, relative cumulative angles were computed. For the correction to proceed, two conditions need to be met: (1) the sum of these relative cumulative angles across both sliding windows must remain below a specific threshold, indicating that both path sections were straight or exhibit negligible curvature (2) the lateral difference between the trajectory and the AV needed to exceed a specific threshold. Based on these conditions, the translation and orientation compensation values were then calculated. 
	For the localization correction module to operate efficiently on system initialization, the AV must start within a 5-meter radius from the path starting point.
	
	In addition, when the lateral difference exceeded a set threshold, the AV was given a slowdown factor to reduce oscillations and keep moving steadily. As soon as a valid localization correction was applied, the slowdown factor was lifted.
	
	\vspace*{-3mm}
	\subsection{Local Path Planning}
	
\begin{figure*}
		\centering 
		\includegraphics[width=1.0\textwidth]{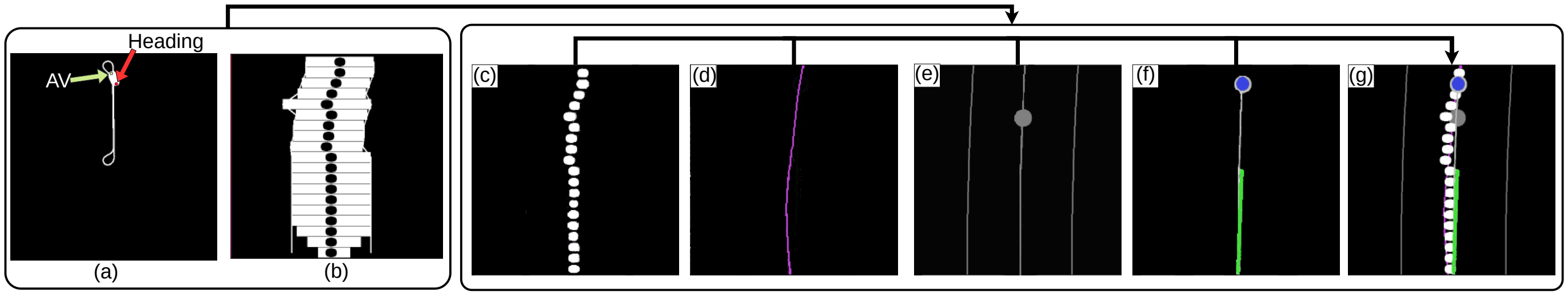}
		\caption{The figure explains in detail the main steps to obtain the final waypoint to use by the controllers. The odometry location with respect to the 2D trajectory (a) is combined with the final drivable nodes (b), represented as black dots, to get the target node. To get into details, the selected nodes in (c), are combined with the global path (d), with the current drivable area direction for reference (e) to get the best node according to the lookahead distance (f). This node is then connected with the aforementioned tangent-based approach, given later to the Pure Pursuit. The combined representation is shown in (g). }
		\label{fig:fullsystemDrivable}
	\end{figure*}

	Following the generation of usable nodes, applying the localization corrections, and the speed penalties, the optimal node was selected based on two criteria: the lookahead distance based on the AV speed and the distance to the nearest goal point on the 2D trajectory. An example of the selected node is illustrated in Figure \ref{fig:fullsystemDrivable}.
	The lookahead distance was calculated using Equation \ref{eqn:dist_calc} and was subsequently used to select a node within the drivable area:
	
	\vspace*{-3mm}
	
	\begin{equation}
		\text{lookaheadDist} = max( 1.0, min( 20.0, K_{D} \cdot v_S ) )
		\label{eqn:dist_calc} 
	\end{equation}
	
	Where scalar constant $K_{D}$ was set as 5.75 and multiplied by the vehicle speed $v_S$ in meters per second (m/s). The $K_{D}$ and 20.0 were selected based on the maximum speed considered in the experiments (50 km/h). Lookahead distances exceeding 20 m, the effective range of the lateral controller, were found to adversely affect navigation on sharply curved roads. When the lookahead point extended beyond this range, the controller could select a target that resulted in an excessively large steering angle, causing the vehicle to approach the curb at a sharp angle and ultimately come to a stop.
	
	The trajectory waypoint to follow was calculated based on the closest point to the lookahead distance, using Equation \ref{eqn:min_score}. The remaining waypoints in front of the AV were taken, and the cumulative distances they covered were calculated. The waypoint to follow was chosen based on the first waypoint where it had a cumulative distance larger than the lookahead distance.
	After obtaining the target 2D trajectory waypoint, the drivable area node to be selected for lateral control was chosen. It was characterized as the one closest to the aforementioned selected 2D trajectory waypoint, according to the lateral distance difference. The chosen node to follow is always within the drivable area.
	\vspace*{-2mm}
	\begin{equation}
		targetNode =  argmin( abs( D_{nodesX} - trajWaypointX) )
		\label{eqn:min_score}  
	\end{equation}
	\vspace*{-2mm}
	
	Where $D_{nodesX}$ is the set of x values of the nodes available to choose from in the drivable area section closest to the lookahead distance. $trajWaypointX$ is the lateral trajectory waypoint value to be followed.

	\subsubsection{Sharp Turn Compensation}
	
\begin{figure}
		\centering
		\includegraphics[width=0.75\linewidth]{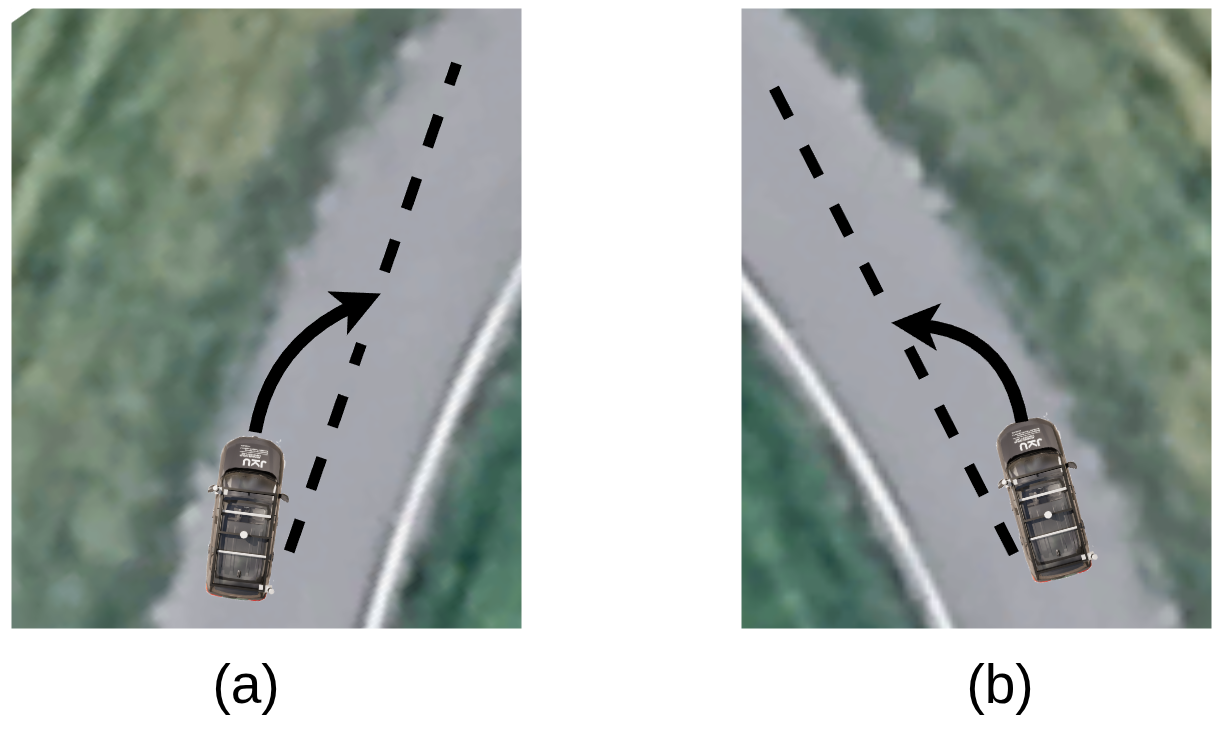}
		\caption{ The following figure illustrates the scenarios in which the sharp turn compensation is applied. In case (a), the vehicle is positioned on the left side of the road, with the drivable area heading oriented in the opposite direction (right). In case (b), the vehicle is positioned on the right side of the road, with the drivable area heading oriented in the opposite direction (left). Module activation in these situations enables the AV to maintain lane centering and prevents off-road deviation. }
		\label{fig:SharpTurns}
	\end{figure}

	After selecting the drivable node to follow, a safety drivable area keeping module was needed, especially when a sharp turn was encountered. A compensation lateral shift was applied to prevent under-steering. If the lateral distance between the selected node and the AV center exceeded 2 meters, and the drivable area heading was inverse to the section where the AV was ( eg: on the right and the drivable area heading was towards the left exceeding a threshold), these conditions activated the sharp turn compensation module as depicted in Figure \ref{fig:SharpTurns}. A temporary offset was added to the selected node to reposition the AV toward the lane center, with the current speed taken into account. At higher speeds, the compensation factor was reduced to prevent unsafe maneuvers. The lateral shift was obtained by Equations \ref{eqn:whipSteer} and \ref{eqn:whipSteer2}.
	\vspace*{-4mm}
	
	\begin{equation}
		emergencyShift = s_{\text{1}} + (s_{\text{2}} - s_{\text{1}}) \cdot \frac{v - v_{\text{min}}}{v_{\text{max}} - v_{\text{min}}}
		\label{eqn:whipSteer}  
	\end{equation}
	Where $s$ denotes the shift multiplier scalar with $s_{1}$ (2.25) and $s_2$ (1.0), with the min and max values respectively, and $v$ is the speed of the AV, with the min and max values respectively. As the vehicle speed $v$ increases, the $emergencyShift$ multiplier decreases.
	\begin{equation}
		latPosition \pm=  drivableAreaWidth * emergencyShift
		\label{eqn:whipSteer2}  
	\end{equation}
	
	Here, $latPosition$ denotes the updated lateral position passed to the controller for performing the emergency steering adjustment, thereby keeping the vehicle within the drivable region, while $drivableAreaWidth$ represents the average width of the drivable-area segments expressed in meters. Note that the resulting shift may exceed the drivable area width itself. This is intentional: the sharp-turn shift is a momentary emergency maneuver, designed to abruptly divert the vehicle's motion within one or two control commands, thereby preventing the vehicle from leaving the road. The commanded lateral offset therefore deliberately over-actuates rather than representing a feasible steady-state position.
	
	\vspace*{-3mm}
	\subsection{Control}
	
	This section provides an overview of the lateral and longitudinal control modules.
	
	\subsubsection{Lateral Controller} 
	
	\paragraph{High-Level}
	Once the final position of the selected node was obtained, it served as input to both the lateral and longitudinal controllers. For lateral control, a version of the Pure Pursuit algorithm \cite{ohta2016pure} was employed. The lateral controller received the angle to the selected node, the lookahead distance, and the vehicle wheelbase as inputs.
	
	The lookahead distance $D_{Ahead}$ was dynamically computed based on the AV speed (multiplied by a scaling factor) and the relative angle $\theta$ between the AV and selected node. Rather than directly calculating $\theta$ using the element-wise arc-tangent function (with correct quadrant selection as per \cite{organisation1999iso}), an alternative approach was employed to enable smoother sharp turn navigation. This approach utilized the aforementioned quadratic Bézier curve calculation, where a quadratic Bézier curve was defined using the AV position, the target node and a control point to ensure a smooth curve. A tangent approximation was derived from the last two points on the Bézier curve, yielding a more responsive steering angle. Figure \ref{fig:bezierVsNormal} illustrates the effect of the Bézier curve approach compared to the direct method. 
	
	The resulting steering angle $\theta$, being time-independent, served as the final input to the vehicle controller, as shown in Equation \ref{eqn:pid5}.
	
	\vspace*{-4mm}
	\begin{equation}
		\begin{split}
			steering_A &= \operatorname{atan2}\left(2.0 \cdot \text{wheelbase} \cdot \sin(\theta), \right. \\
			&\quad \left. \text{lookaheadDist}\right)
			\label{eqn:pid5}.
		\end{split}
	\end{equation}
	Where $steering_A$ is the steering angle to the target node to follow

	\paragraph{Low-Level}
	Before the final control command is sent to the AV, it was given to a P controller, with the p value of $0.05$ and a limit of $5\pm$, denoting steering torque. The controller gave the final torque output based on the current steering angle of the AV and the desired steering angle given by the high-level Pure Pursuit control. These values were selected based on previous experiments conducted in a platooning configuration, where they demonstrated optimal performance in both simulation \cite{sabry2025lidar} and real-world testing.
	
	\subsubsection{Longitudinal}
	
	\paragraph{High-Level}
	For the longitudinal control, the vehicle operated on a distance-based speed reduction in the event of a present obstacle or an approaching curve, shown in Equations \ref{eqn:brake} and \ref{eqn:finalSpeed}.

	\vspace*{-4mm}
	\begin{equation}
		\begin{split}
			fullLookaheadDist = max( 1.0, K_{D} \cdot v_S ) \\
			brakeRange = fullLookaheadDist * 0.8
		\end{split}
		\label{eqn:brake}
	\end{equation}
	Where the $brakeRange$ was measured to be 64 meters at 50 km/h and $fullLookaheadDist$ is the uncapped lookahead distance.
	\vspace*{-1mm}
	\begin{equation}
	\mathit{speedRatio}_{\mathrm{AV}} =
	\begin{cases}
		\frac {obsDist} {brakeRange}, & \mathit{obsDist} \leq \mathit{brakeRange} \\
		1, & \text{otherwise}
	\end{cases}
		\label{eqn:finalSpeed}
	\end{equation}
	
	\vspace*{-1mm}
	
	Here, the AV speed ratio $speedRatio_{AV}$ is determined by the distance from the AV to the nearest obstacle, normalized by the braking range. If the obstacle lies within the braking range, the ratio is given by this normalized distance; otherwise, it saturates at 1. The resulting ratio is then multiplied by the defined maximum speed of 13.88 m/s (50 km/h).
	
	\paragraph{Low-Level}
	
	Before the final control command was sent to the AV, the desired speed was passed to a P controller with a proportional gain of $0.5$, with a lower limit of -3.0 for braking and an upper limit of 2.0 for acceleration. Based on the difference between the desired speed and the current speed of the AV, the controller produced the final acceleration command. The gain was empirically tuned for the AV in the test environment.
	
	\vspace*{-3mm}
	\section{Experimental Setup}
	\vspace*{-2mm}
	This section presents the setup used for evaluation, the hardware and the simulation parameters for the proposed AutoNav in BLUE system.
	\vspace*{-3mm}
	\noindent \subsection{The Simulation Vehicle Setup }
	All the experiments were conducted on the 3DCoAutoSim simulation setup with the CARLA simulator, using a vehicle with a sensor setup similar in placement to the JKU-ITS research vehicle \cite{certad2022jku}.
	The proposed system utilized a LiDAR with 64 layers mounted on the center of the vehicle as well as a single camera. The LiDAR was used for both the proposed system as well as the odometry module used in this work. The proposed approach was implemented in C++, using OpenCV, and ROS \cite{quigley2009ros} (version 2 Rolling). All experiments and tests were carried out on a laptop with an Intel i7-11700H 8-core processor using $32GB$ of RAM, running Ubuntu version $20.04$, with an RTX 3080 GPU. As a note, aside from the platooning case, where the lead vehicle is detected by YOLOv4 as aforementioned, the GPU was not used to run the proposed system.

	\vspace*{-3mm}
	\subsection{Simulation}
	\vspace*{-1mm}
	
	\begin{table*}[t]
		\centering
		\caption{The variants of the proposed infrastructure-independent automated software stack to show the effects of each module}
		\label{tab:variable_runs}
		\resizebox{0.8\textwidth}{!}{%
			\begin{tabular}{|c|*{8}{c|}}
				\hline
				\rotatebox{50}{\textbf{Runs}} &
				\rotatebox{50}{\textbf{Dynamic VP ROI}} &
				\rotatebox{50}{\textbf{VP to BEV}} &
				\rotatebox{50}{\textbf{Localization Correction}} &
				\rotatebox{50}{\textbf{Dynamic Offset}} &
				\rotatebox{50}{\textbf{Slowdowns}} &
				\rotatebox{50}{\textbf{Tangent Angle}} &
				\rotatebox{50}{\textbf{Sharp Turn Compensation}} &
				\rotatebox{50}{\textbf{VP Lane Compensation}} \\ \hline
				
				1 & \textcolor{green}{\checkmark} & \textcolor{green}{\checkmark} & \textcolor{green}{\checkmark} & \textcolor{green}{\checkmark} & \textcolor{green}{\checkmark} & \textcolor{green}{\checkmark} & \textcolor{green}{\checkmark} & \textcolor{green}{\checkmark} \\ \hline
				2 & \textcolor{red}{$\times$} & \textcolor{green}{\checkmark} & \textcolor{green}{\checkmark} & \textcolor{green}{\checkmark} & \textcolor{green}{\checkmark} & \textcolor{green}{\checkmark} & \textcolor{green}{\checkmark} & \textcolor{green}{\checkmark} \\ \hline
				3 & \textcolor{green}{\checkmark} & \textcolor{red}{$\times$} & \textcolor{green}{\checkmark} & \textcolor{green}{\checkmark} & \textcolor{green}{\checkmark} & \textcolor{green}{\checkmark} & \textcolor{green}{\checkmark} & \textcolor{green}{\checkmark} \\ \hline
				4 & \textcolor{green}{\checkmark} & \textcolor{green}{\checkmark} & \textcolor{red}{$\times$} & \textcolor{green}{\checkmark} & \textcolor{green}{\checkmark} & \textcolor{green}{\checkmark} & \textcolor{green}{\checkmark} & \textcolor{green}{\checkmark} \\ \hline
				5 & \textcolor{green}{\checkmark} & \textcolor{green}{\checkmark} & \textcolor{green}{\checkmark} & \textcolor{red}{$\times$} & \textcolor{green}{\checkmark} & \textcolor{green}{\checkmark} & \textcolor{green}{\checkmark} & \textcolor{green}{\checkmark} \\ \hline
				6 & \textcolor{green}{\checkmark} & \textcolor{green}{\checkmark} & \textcolor{green}{\checkmark} & \textcolor{green}{\checkmark} & \textcolor{red}{$\times$} & \textcolor{green}{\checkmark} & \textcolor{green}{\checkmark} & \textcolor{green}{\checkmark} \\ \hline
				7 & \textcolor{green}{\checkmark} & \textcolor{green}{\checkmark} & \textcolor{green}{\checkmark} & \textcolor{green}{\checkmark} & \textcolor{green}{\checkmark} & \textcolor{red}{$\times$} & \textcolor{green}{\checkmark} & \textcolor{green}{\checkmark} \\ \hline
				8 & \textcolor{green}{\checkmark} & \textcolor{green}{\checkmark} & \textcolor{green}{\checkmark} & \textcolor{green}{\checkmark} & \textcolor{green}{\checkmark} & \textcolor{green}{\checkmark} & \textcolor{red}{$\times$} & \textcolor{green}{\checkmark} \\ \hline
				9 & \textcolor{green}{\checkmark} & \textcolor{green}{\checkmark} & \textcolor{green}{\checkmark} & \textcolor{green}{\checkmark} & \textcolor{green}{\checkmark} & \textcolor{green}{\checkmark} & \textcolor{green}{\checkmark} & \textcolor{red}{$\times$} \\ \hline
		\end{tabular}}
		\label{tab:variationsSystem}
	\end{table*}
	
	To simulate the environment and the system, the 3DCoAutoSim simulation setup was used ~\cite{artal-villa_extension_2019, hussein20183dcoautosim, olaverri2018connection, michaeler20173d}, with the CARLA simulator \cite{dosovitskiy_carla_2017}. The api from CARLA was used in C++, with synchronous mode, physics stepping set to 100 steps, and an execution time of 0.0005 seconds per step. This was to ensure the physics of the simulated vehicle is calculated fast enough to reduce non-realistic behaviour, as well as reducing the non-deterministic behaviour of the vehicle. The use of C++ was crucial, as using the python API yielded unidentified behaviours such as extreme slowdowns in data acquisition as well as overloading the hardware used.
	\vspace*{-4mm}
	\subsection{Testing Simulation Environment}
	A digital twin of the Digitrans track, located in St. Valentin, Upper Austria, Austria, was generated \cite{digitrans}. The Roadrunner program was used \cite{MathWorks_RoadRunner_R2024b} from Mathworks and the generated map was built with CARLA in Unreal Engine 4 \cite{unrealengine426}.

	\vspace*{-2mm}
	\subsection{Simulation Testing Scenarios}
	
	To test the effectiveness of each modules in the proposed system, multiple variations of the infrastructure-independent software stack were created, as per Table \ref{tab:variationsSystem}.
	
	Where each setup is explained as below:
	
	\paragraph{Run 1} All the modules within the proposed infrastructure-independent autonomous software stack were activated.
	\paragraph{Run 2} Dynamic VP ROI was deactivated to see how much deviation results from a wide ROI.
	\paragraph{Run 3} VP to BEV was deactivated to see how the system will deal with sharp turns.
	\paragraph{Run 4} Localization Correction was deactivated to see how the system will deal with inaccurate cold-start headings.
	\paragraph{Run 5} Dynamic Offset was deactivated to see how having a static drivable area safety margin will deal with wide and narrow roads.
	\paragraph{Run 6} All Slowdowns were deactivated, excluding the obstacles, to see the stabilization effect of the module.
	\paragraph{Run 7} Tangent Angle was deactivated, to see the performance of direct steering angles in sharp curves.
	\paragraph{Run 8} Sharp Turn Compensation was deactivated, to see how the system deals with sharp turns, and if it is able to stay centered without getting uncomfortably close to the drivable area edges.
	\paragraph{Run 9} VP Lane Compensation was deactivated, to see how the sparsity of the VP updates affects the system.
	
	\vspace*{-4mm}
	\subsection{ Used Metrics }
	To measure the stability of the proposed infrastructure-independent system, the Relative Pose Error (RPE), which is the error in relative motion between the ground truth (GT) trajectory to be followed and the path that the AV actually traversed is calculated, generating the Root Mean Square Error (RMSE) for translation and orientation as used in \cite{sabry2022generic, sabry2019ground}, and the KITTI dataset \cite{geiger2012we}. The Standard deviation (Std) was also calculated to measure operational consistency. The only change in the metrics, is the use of sequence lengths from 100 meters till 2200 meters, instead of the default 100 meters - 800 meters, to cover the whole track route used. In addition, each setup  is visually monitored to check if it completed the full track or if it $Did \; Not \; Finish$ (DNF), as well as if it went off track.  Finally, the distance traveled by each system and its variants is reported. For runs classified as DNF, the average distance represents the distance traveled before the vehicle deviated from the intended route. For successfully completed runs, the distance corresponds to the full route length of 2,272 meters. These metrics used help show how each module contributes to the stability of AutoNav in BLUE.
	
	\vspace*{-3mm}
	\section{Results}
	\noindent In this section, the results of the proposed software stack in simulation will be discussed with qualitative and quantitative measures.
	
	During the test scenarios, each of the modules within the proposed software stack had a different effect. With the full infrastructure-independent stack, the AV was able to traverse the 2.272 km distance successfully. Each test was repeated 5 times and the results in Table \ref{tab:performance} represent the average error of those 5 runs. All runs were initiated from the same starting position (2 meter longitudinal offset) with identical heading offsets (1 degree offset). To assess the accuracy with which the goal-reaching runs traversed the intended path, the mean and maximum Cross-Track Error (CTE) are provided as evaluation metrics. Despite operating the simulation in synchronous mode, minor variations in the proposed system behaviour were observed across repetitions. However, these variations did not affect the outcome of any tested configuration: each configuration consistently succeeded or failed across all five repetitions. This consistency was observed for all configurations reported in Table \ref{tab:performance}. Overall, the proposed modules were crucial for a $Triple\; no\; GIM$ scenario to ensure the vehicle can traverse a full route and reach the destination. The results are discussed in detail below.

	\subsubsection{Qualitative Results}
	
\begin{figure*}
		\centering
		\includegraphics[width=\textwidth]{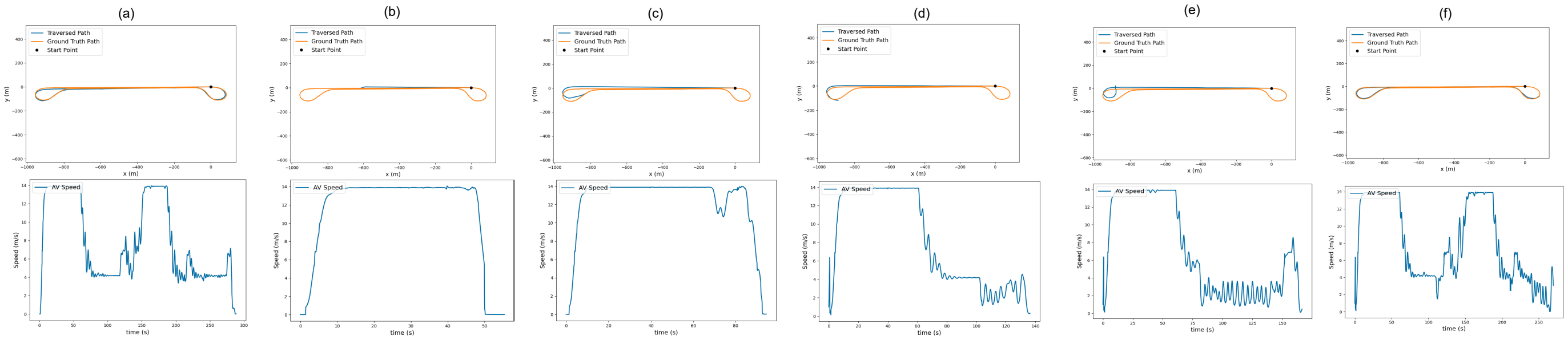}
		
		\caption{The Figure shows plots of the AV traversals for the baseline run (a) compared to failure cases denoting a DNF case and veering of track. (b) shows the run with the disabled localization correction. (c) shows the run with no slowdowns. (d) excluded the steering angle based on the Bézier curve. (e) used static drivable area offsets and (f) disabled the VP-based drivable area splitting. The top row represents the odometry traversal compared to the ground truth path and the bottom row shows the speed profile of the vehicle in simulation.}
		\label{fig:runsSim1Five}
	\end{figure*}

	For the qualitative results, Figure \ref{fig:runsSim1Five} illustrates the  traversed routes by each unique setup alongside the corresponding speed profile for the AV. Only the baseline alongside the DNF cases are shown, as the rest of the cases had slight differences, and all the runs are explained in the quantitative results section below.
	
	\paragraph{Baseline (run 1)} With all modules activated, the AV successfully and smoothly traversed the full track as shown by the odometry compared to the ground truth path. Within the speed profile, the traversal of both straight lines can be seen with the stable regions at approximately 14 m/s , followed by slowdowns and speed ups around and within the curves. This setup finished the route and did not get off track.
	
	\paragraph{DNF cases} In run 3, disabling the VP to BEV drivable area affected the performance, especially in sharp curves, where the sparse LiDAR-Camera drivable area falsely mixed left and right edge points causing the AV to go slightly off track within the second loop / turn, it veered off track and got stuck in front of a tree with a DNF.
	
	In run 4, disabling the localization correction module, as expected, had the worst effect on the performance. Disabling the corrections, made the AV continuously change lanes to reach the falsely projected 2D Trajectory resulting in finding a gap within the drivable area without a solid line, stopping with emergency braking to avoid an obstacle.
	
	In run 5, disabling the dynamic offset resulted in instability in curves, especially in wider lanes within a curve. The offset used in the straight lane failed to make the AV traverse it without overstepping the road edges, especially without solid pavements. This resulted in the AV veering off in the first loop / turn and stopping almost midway.
	
	In run 6, disabling all slowdowns except for the obstacles proved to be problematic, as the AV went through curves at very high speeds, and did not have enough time to take sharp curves properly, resulting in veering off the track and stopping before an obstacle.
	
	In run 7, not using the Tangent-Based Angle based on the Bézier curve caused the steering of the vehicle to be less reactive, resulting in under-steering in curves.

	\subsubsection{Quantitative Results}
	
	\begin{figure*}
		\centering
		\includegraphics[width=0.9\textwidth]{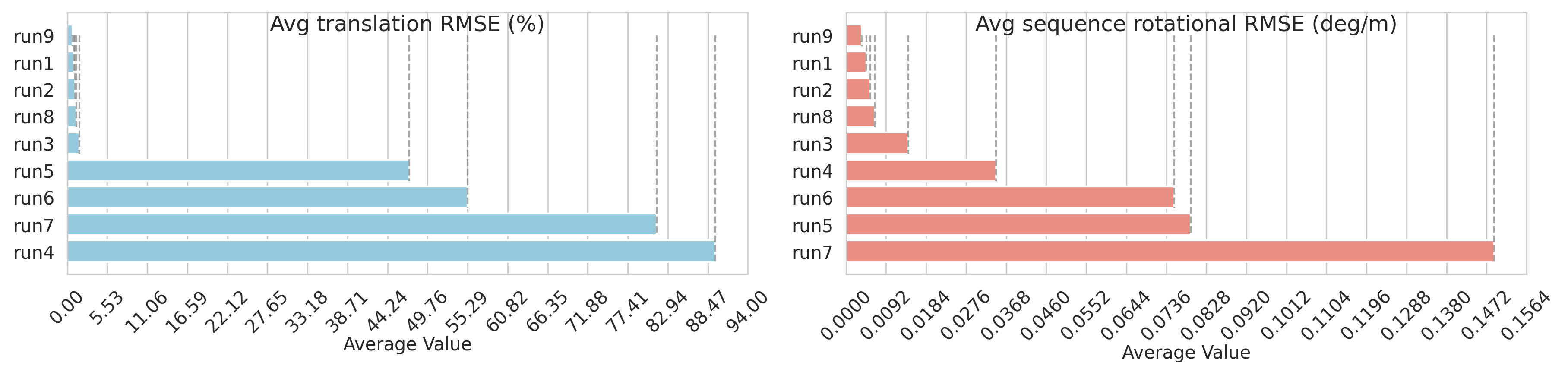}
		\caption{The figure shows the scores of the runs in ascending order, top to bottom, based on the metric in each table.}
		\label{fig:barPlotsSorted}
	\end{figure*}

	\begin{table*}
		\centering
		\caption{ The table shows the mean and standard deviation of the test runs using the translation and rotation RMSE, along with the mean and maximum cross-track error (CTE) of the goal-reaching runs. }
		\label{tab:performance}
		\resizebox{1.0\textwidth}{!}{%
			\setlength{\tabcolsep}{4pt}
			\begin{tabular}{|c|c|c|c|c|c|c|c|c|c|c|c|c|}
				\toprule
				Software Stack & Run &
				\multicolumn{2}{c|}{Trans.\ RMSE (\%)} &
				\multicolumn{2}{c|}{Rot.\ RMSE (deg/m)} &
				\multicolumn{2}{c|}{CTE (m)} &
				\multicolumn{2}{c|}{Dist.\ (m)} &
				\multicolumn{2}{c|}{Additional Metrics} \\
				\cmidrule(lr){3-4} \cmidrule(lr){5-6} \cmidrule(lr){7-8} \cmidrule(lr){9-10} \cmidrule(lr){11-12}
				& & Mean & Std & Mean & Std & Mean & Max & Mean & Std & Reached Goal & Off-Track \\
				\midrule
				AutoNav in BLUE & 1 & 0.93948 & 0.86574 & 0.00473 & 0.00448 & 2.06 & 5.40 & 2272.16534 & 0.09272 & yes & no \\
				& 2 & 1.09505 & 0.76439 & 0.00558 & 0.00387 & \textbf{1.85} & \textbf{5.12} & 2272.24525 & 0.06407 & yes & no \\
				& 3 & 1.66077 & 1.56781 & 0.01427 & 0.01490 & -- & -- & 2217.28698 & 75.08467 & DNF & yes \\
				& 4 & 89.52341 & 5.60846 & 0.03448 & 0.00607 & -- & -- & 630.91804 & 29.07217 & DNF & yes \\
				& 5 & 47.21844 & 36.97198 & 0.07918 & 0.06087 & -- & -- & 1535.13718 & 591.35662 & DNF & yes \\
				& 6 & 55.29316 & 26.58542 & 0.07539 & 0.03328 & -- & -- & 1370.33438 & 395.15632 & DNF & yes \\
				& 7 & 81.38404 & 2.07179 & 0.14891 & 0.01237 & -- & -- & 1080.85322 & 14.00589 & DNF & yes \\
				& 8 & 1.28752 & 1.13196 & 0.00662 & 0.00596 & 1.90 & 5.35 & 2272.20724 & 0.09332 & yes & no \\
				& 9 & \textbf{0.73072} & \textbf{0.68332} & \textbf{0.00363} & \textbf{0.00351} & 2.03 & 5.40 & 2272.24210 & 0.05952 & yes & no \\
				AutoNav in CLUE \cite{sabry2024autonav} & - & 91.53619 & 0.25101 & 0.00341 & 0.00182 & -- & -- & 661.97291 & 41.37691 & DNF & yes \\
				\bottomrule
		\end{tabular}}
	\end{table*}
	
For the quantitative results, Figure \ref{fig:barPlotsSorted} and Table \ref{tab:performance} are explained below. In addition to the translation and rotation RMSE, the mean and maximum CTE are reported for the runs that reached the goal. The CTE denotes the lateral deviation of the estimated trajectory from the aligned ground-truth route: the mean reflects the overall path-tracking accuracy, whereas the maximum captures the worst-case lateral excursion during sharp turns or transient control jitter. 

Run 9 (disabled VP lane compensation) achieved the least translational RMSE ($0.731\%$) with the least standard deviation ($0.683$), as well as the least rotation RMSE ($0.00363$ deg/m): fewer heading deviations yield a more stable path, indicating that the compensated VP lane can introduce additional noise into the perception module, increasing control jitter. In terms of CTE, run 9 achieved a mean of $2.03$ meters and a maximum of $5.40$ meters, comparable to the baseline (run 1: $2.06$ and $5.40$ meters). The improvement from disabling lane compensation lies in the stability of the estimated pose rather than in lateral path-tracking accuracy, indicating that the compensation-induced noise predominantly affects the estimated heading and along-track components of the trajectory rather than its lateral position on the route.

The module continuously updates the VP to improve the estimated scene heading and enable a more reliable LiDAR-based drivable-area split, particularly on curved roads, under more conservative ROI validation. Since lane markings and road boundaries are detected on both sides of the road in most areas in the test environment, intermittent lane compensation may instead introduce fluctuations in the VP estimate.

The proposed VP-based lane compensation module is primarily intended for road segments where only one boundary (left or right) is detectable. In such segments, it updates the drivable-area split whenever a valid VP estimate is available, enabling timely heading corrections that reduce the risk of the vehicle approaching or crossing the road boundary, particularly when LiDAR points are incorrectly assigned to the opposite side of the split. This module is therefore optional within an urban environment with well-structured lanes.
For the baseline (run 1), the translational error was slightly higher ($0.939\%$), approximately $0.001$ (deg/m) off with respect to run 9. Its lateral accuracy is equivalent to run 9, with a mean CTE of $2.06$ meters and a maximum of $5.40$ meters: in the test environment considered here, where lane markings and road boundaries are detected on both sides of the road, the VP lane compensation does not degrade the lateral tracking of the route. However, it can be crucial in more challenging scenarios, such as rural roads where only one road edge can be detected.

In run 2, disabling the dynamic VP ROI resulted in less stability, as reflected in the rotation heading error of $0.00558$ (deg/m) and an elevated translation RMSE of $1.095\%$: at higher speeds, the vehicle is allowed a wider range of lateral motion, giving slight instability in straight lines but more significant variations in curves. This setup still stayed on track and reached
the destination, recording the lowest mean and maximum CTE ($1.85$ and $5.12$ meters). The instability from disabling the dynamic ROI therefore manifests primarily as along-track and heading jitter, which inflates the point-to-point translation RMSE, rather than as lateral deviation from the route.
In run 8, disabling the sharp edge compensation increased the motion jitter, hence the slightly higher translation error of $1.29\%$, due to a less sharp steering response that makes the AV slower to return to the path center in curves. Consistently with run 2, the CTE remained low (mean $1.90$ meters, maximum $5.35$ meters), confirming that the elevated RMSE reflects estimation jitter rather than an actual lateral departure from the route, with no major instability.
	
	\paragraph{DNF cases}
	
	In run 3, disabling the VP to BEV drivable area split did affect the performance, mainly in sharp curves depicted by veering off track, hence the increased translation error of $1.66\%$  and the increased rotational errors compared to the GT path with RMSE of $0.0143$ (deg/m). 
	
	This run exhibited a low translational RMSE because the vehicle deviated from the intended route only during the second loop / turn, near the end of the track. Having successfully navigated more than 90$\%$, of the route, the vehicle accumulated relatively little positioning error before failing to complete the final sharp turn. The average distance traveled was 2,217 m, approximately 55 meters short of the 2,272 meter route. This failure could have been prevented by activating the proposed module, which is designed to improve navigation through sharp curves.

	In run 5, disabling the dynamic offset resulted in instability in curves with wide lanes. Since the curve sections were without physical obstacles, getting too close to lanes with gaps causing the system to falsely go beyond the lane and veer off track, just covering $1535$ meters. With a translational error of $47.22\%$, comparatively high rotational RMSE of $0.0792$ (deg/m), this module is deemed critical for operation.

	\begin{table*}[ht]
		\centering
		\caption{ The table reports the maximum, mean, and standard deviation (Std) of the execution time per processed frame for each module of the proposed system, expressed in milliseconds. The Full System row represents directly measured end-to-end execution times. Since individual modules do not necessarily reach their maximum execution times within the same frame, the sum of their maxima does not equal the maximum end-to-end execution time. }
		\label{tab:timing_stats}
		\begin{tabular}{lrrr}
			\toprule
			\textbf{Module} & \textbf{Max\ (ms)} & \textbf{Mean (ms)} & \textbf{Std.\ dev.\ (ms)} \\
			\midrule
			Localization update and correction        &   1.2585 & 0.8289 & 0.2418 \\
			Perception                                & 9.96564 & 7.7397 & 1.0958 \\
			\quad Lidar Obstacle Detection            &  1.51392 & 1.0079 & 0.1616 \\
			\quad Illumination Invariance             &  2.49232 & 2.0443 & 0.3073 \\
			\quad Camera Projection + Lane Detection &  2.88476 & 2.1434 & 0.4783 \\
			\quad Processing and module connections\textsuperscript{a} & 3.07464 & 2.5441 & 0.3568 \\
			Planning + Control                        &  3.61224 & 0.7936 & 0.7980 \\
			General processing and connections\textsuperscript{b} & 6.09702 & 2.73006 & 0.46892 \\
			Full System (end-to-end)                  & 18.491 & 12.0931 & 1.8206 \\
			\bottomrule
		\end{tabular}
		\\[4pt]
		\footnotesize
		\textsuperscript{a} Perception $-$ (Lidar $+$ Illumination Invariance $+$
		(Camera Projection $+$ Lane Detection) ), computed per processed frame.\\
		\textsuperscript{b} Full System $-$ ( Localization update and correction $+$
		Perception $+$ (Planning $+$ Control) ), computed per processed frame.\\
	\end{table*}

	In run 6, disabling slowdowns was problematic, as the AV went through curves at high speeds, resulting in veering off the track almost halfway with $1370$ meters with causing a translational error of $55.29 \%$ and elevated rotational RMSE of $0.0754$ (deg/m).
	
	In run 7, not using the Bézier tangent-based angle, caused the steering of the vehicle to be less reactive, making it very difficult to navigate through curves, resulting in under-steering and veering off the track at $1081$ meters with a significant translation error of $81.38\%$ and elevated rotational RMSE of $0.149$ (deg/m).

	For the most effective module, the worst scores denote that the disabled module mattered most, which can be seen in run 4 (Localization correction). Given tests are conducted in a $Triple\; no\; GIM$ scenario, real-time correction cannot be ignored. This is represented with the worst translational error for this proposed AutoNav in BLUE system variant with $89.52 \%$ and a rotation RMSE of $0.0345$ (deg/m) and covering approximately a quarter of the route with $630.91$ meters.
	
	For comparison, AutoNav in CLUE, an earlier system developed for closed-campus environments and, to the best of the authors' knowledge, one of the very few \cite{furgale2010visual} previously reported systems capable of operating without prior GPS information, was evaluated under the same conditions. AutoNav in CLUE operated at a target speed of 10 km/h with an initial heading error of 0.6 degrees, consistent with its defined ODD. The stack relies exclusively on LiDAR data, without camera input, and requires physical road boundaries, such as raised curbs or other protrusions, to distinguish traversable areas from obstacles. Consequently, it cannot detect lane markings. In the absence of real-time localization corrections, the vehicle continued along a straight trajectory until encountering a tree, where it came to a stop. AutoNav exhibited the poorest performance among the evaluated systems, with a translational RMSE of $91.53\%$ and a distance traveled of $661.9$ meters, corresponding to approximately $29\%$ of the total route.
	MapLite, which is included in the comparative analysis presented in Tables \ref{tab:nav-comparison} and \ref{tab:nav-comparison2}, could not be evaluated experimentally under the same conditions for several reasons. First, it does not incorporate camera-based perception and therefore cannot use visual lane markings for navigation. Second, it assumes the availability of GPS positioning at initialization. Third, it requires standard definition (SD) maps during operation. Finally, to the best of the authors' knowledge, its implementation has not been made publicly available, preventing direct experimental evaluation.
	
	Figure \ref{fig:barPlotsSorted} sorts the performance of the proposed system variants according to each metric which aligns with the aforementioned explanation within this section. 
	
	During the experiments, execution times were measured for each module individually. In addition, the total execution time of the full system was measured end-to-end, encompassing the entire processing pipeline of each frame. These measurements are reported in Table \ref{tab:timing_stats}.
	
	\vspace*{-3mm}
	\subsection{Discussion}
	The primary contribution of this work is the development of AutoNav in BLUE, a infrastructure-independent automated waypoint navigation software stack designed to traverse environments with identifiable road features, such as pavements, ground protrusions, color contrasts, or lane markings. The integrated fallback modules integrate dedicated mechanisms for both LiDAR and camera systems, including:
	Illumination-invariant operation, fallback localization correction and deterministic and fast generic LiDAR-based obstacle detection.
	
	Fully implemented in ROS and C++, the proposed stack achieves an average execution time sub 20 ms. This ensures reduced computational load, enabling real-time operation and facilitating future deployment in real-world environments. Additionally, the stack operates in a $Triple\; no\; GIM$ scenario.
	\vspace*{-6mm}
	\subsection{Limitations}
	While the proposed stack demonstrates strong performance, it has some limitations: 1. Further validation in diverse conditions (e.g., snow, fog) is needed 2. The starting point must be visually identified from the scene to align closely with the actual 2D trajectory start. Performance degrades if the initial positioning error exceeds a 5-meter radius 3. Inaccurate odometry algorithms significantly degrade system performance.
	
	\vspace*{-2mm}
	\section{Conclusion and Future Work}
	\noindent 

	This work presents AutoNav in BLUE, an infrastructure-independent automated software stack for autonomous navigation in structured environments. By integrating illumination-invariant perception, fallback localization correction, and deterministic LiDAR-based obstacle detection, the system operates in the absence of external information while maintaining real-time performance. With an average execution time sub 20 ms, at least twice the sensor frequency, the stack minimizes computational overhead, thereby enabling parallel program execution. 

	Furthermore, the proposed system can initiate operation during communication blackouts without a prior map, provided that preexisting 2D trajectories are available, without relying on OpenStreetMap, in a $Triple\; no\; GIM$ scenario.
	
	Although the system demonstrated strong performance in the simulated test scenario, future work should focus on evaluating its robustness and generalization under a wider range of environmental conditions, including adverse weather (e.g., snow and fog) and varying illumination levels, reducing dependency on precise initial positioning (currently limited to a 5-meter radius) and enhancing robustness to odometry inaccuracies. Another direction for future work is to integrate the proposed navigation stack alongside an infrastructure-dependent system, enabling it to serve as a fallback when the primary system becomes unavailable or unreliable.
	
	These improvements will further solidify the stack’s utility as an infrastructure-independent solution for autonomous systems.
	
	\vspace*{-5mm}
	\section*{Acknowledgment}
	\vspace*{-2mm}
	This work was funded by the Austrian Research Promotion Agency (FFG), PDrive, project number: 12451001.
	
	\vspace*{-3mm}
	\bibliographystyle{IEEEtran}
	\bibliography{New_IEEEtran_how-to}

	\vspace*{-15mm}
	\begin{IEEEbiography}[{\includegraphics[width=1in,height=1.25in,clip,keepaspectratio]{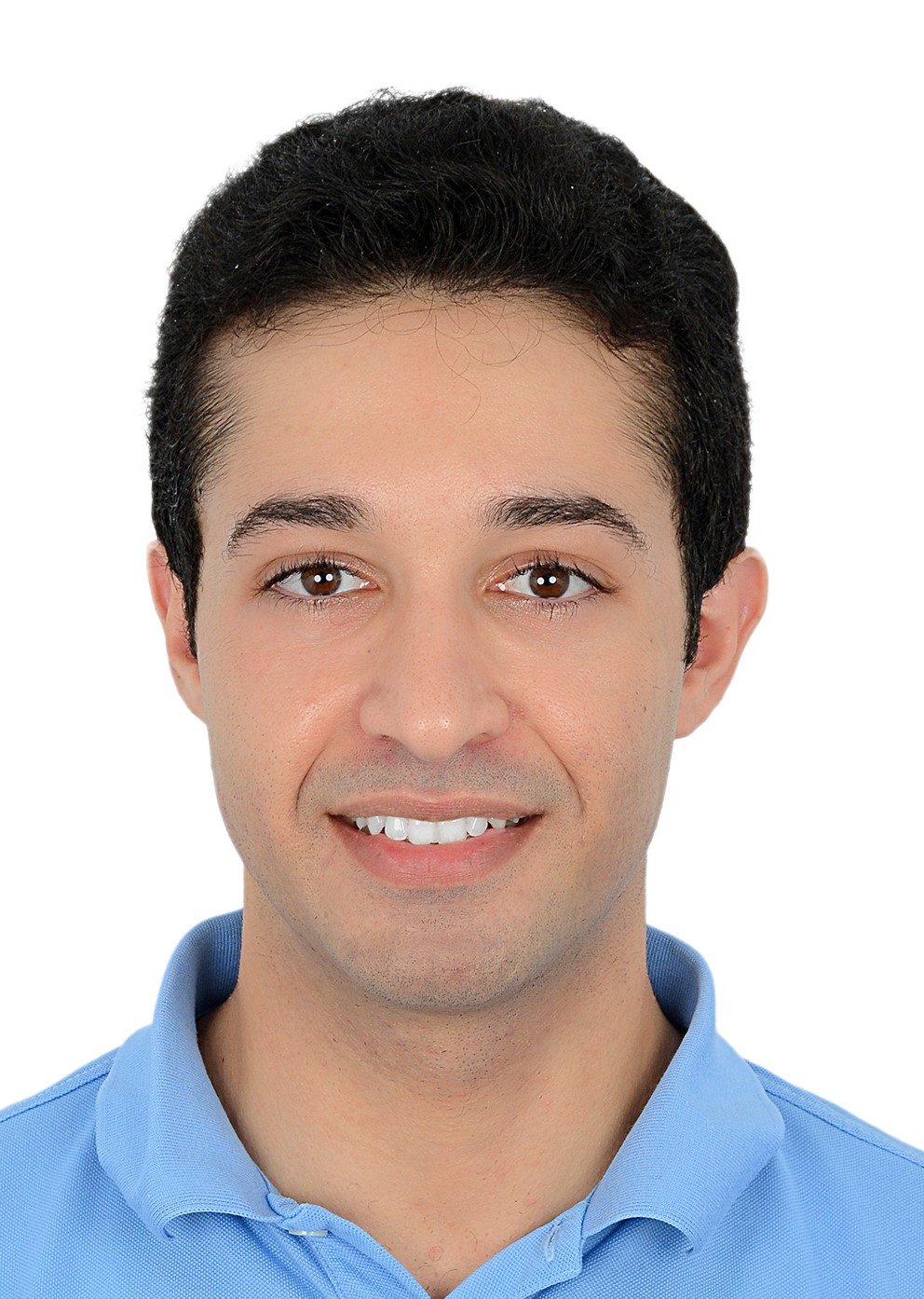}}]{Mohamed Sabry MSc}
		is currently a PhD candidate under the supervision of Prof. Cristina Olaverri-Monreal at the Intelligent Transport Systems Department in the Johannes Kepler University in Linz, Austria. He received his MSc degree in Digital Media Engineering and Technology at the German University in Cairo (GUC), with the Master's thesis conducted in collaboration with the Institute of Measurement, Control and Microtechnology (MRM) at Ulm University. He also conducted multiple research stays in Germany and Spain. His research scope includes Computer Vision, Image Processing, Deep Learning, Platooning and Autonomous Fallback / Infrastructure Independent systems.
	\end{IEEEbiography}
	\vspace*{-15mm}
	\begin{IEEEbiography}[{\includegraphics[width=1in,height=1.25in,clip,keepaspectratio]{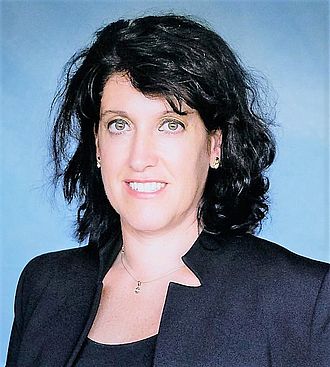}}]{Univ.-Prof. Dr. Cristina Olaverri-Monreal}
		
		is a full professor and head of the Department Intelligent Transport Systems at the Johannes Kepler University Linz, in Austria. Prior to this position, she led diverse teams in the industry and in the academia in the US and in distinct countries in Europe.
		She is the IEEE Division IX Director and member of the 2026-2027 IEEE Board of Directors and served as the president of the IEEE Intelligent Transportation Systems Society (IEEE ITSS) for the years 2022 and 2023. She also holds the position of chair for the Technical Activities Committee (TAC) on Human Factors in Intelligent Transportation Systems and is the founder and chair of the Austrian IEEE ITSS chapter. Prof. Olaverri is a senior/associate editor and editorial board member of several journals in the field, including the IEEE ITS Transactions and IEEE ITS Magazine.
		She received her PhD from the Ludwig-Maximilians University (LMU) in Munich in cooperation with BMW. Her research aims at studying solutions for an efficient and effective transportation focusing on minimizing the barrier between users and road systems. To this end, she relies on the automation, wireless communication and sensing technologies that pertain to the field of Intelligent Transportation Systems (ITS).
		Furthermore, she is an expert for the European Commission on "Automated Road Transport" and consultant and project evaluator in the field of ICT and “Connected, Cooperative Autonomous Mobility Systems” for various EU and national agencies as well as organizations in Germany, Sweden, France, Ireland, etc. In 2017, she was the general chair of the “IEEE International Conference on Vehicles Electronics and Safety” (ICVES 2017). She was awarded the “IEEE Educational Activities Board Meritorious Achievement Award in Continuing Education” for her dedicated contribution to continuing education in the field of ITS. She has also been recently awarded with the prestigious 2023 IEEE MGA Diversity and Inclusion Award.
		\end{IEEEbiography}
	
\end{document}